\documentclass[11pt]{article}

\usepackage{amssymb,amsmath,amsthm,bbm,bm}
\usepackage{verbatim,float,url,dsfont}
\usepackage{graphicx,subcaption,psfrag}
\usepackage{mathtools,enumitem}
\usepackage{multirow}
\usepackage{ragged2e}
\usepackage{xr-hyper}
\usepackage{caption}
\usepackage{array}

\usepackage[utf8]{inputenc} 
\usepackage[T1]{fontenc}    
\usepackage{booktabs}       
\usepackage{nicefrac}         
\usepackage{microtype}      

\usepackage[dvipsnames]{xcolor} 
\definecolor{hunyuanblue}{HTML}{1E4A8F}
\usepackage{pifont} 
\usepackage{etoc} 
\usepackage{tikz} 
\usepackage{pgfplots}  
\pgfplotsset{compat=1.16}  

\ifdefined\TimesFont 
\usepackage{times} 
\fi

\ifdefined\ParSkip 
\usepackage{parskip} 
\fi

\newtheorem*{assumption*}{\assumptionnumber}
\providecommand{\assumptionnumber}{}


\makeatletter
\newcommand*\rel@kern[1]{\kern#1\dimexpr\macc@kerna}
\newcommand*\widebar[1]{%
  \begingroup
  \def\mathaccent##1##2{%
    \rel@kern{0.8}%
    \overline{\rel@kern{-0.8}\macc@nucleus\rel@kern{0.2}}%
    \rel@kern{-0.2}%
  }%
  \macc@depth\@ne
  \let\math@bgroup\@empty \let\math@egroup\macc@set@skewchar
  \mathsurround\z@ \frozen@everymath{\mathgroup\macc@group\relax}%
  \macc@set@skewchar\relax
  \let\mathaccentV\macc@nested@a
  \macc@nested@a\relax111{#1}%
  \endgroup
}
\makeatother

\def\1{\bm{1}}

\usepackage{hunyuan}
\usepackage{XCharter}

\usepackage[capitalize,noabbrev]{cleveref}
\usepackage{tabularx}
\usepackage[most]{tcolorbox}
\usepackage{wrapfig}
\usepackage{xspace}
\usepackage{fancyhdr}
\usepackage{xurl}
\usepackage{longtable}
\usepackage{colortbl}
\usepackage{listings}
\usepackage{needspace}
\usepackage{placeins}
\usepackage{textcomp}
\usetikzlibrary{arrows.meta,positioning,shapes.geometric,fit,backgrounds}

\usepackage{xcolor}
\usepackage{hyperref}

\definecolor{linkblue}{RGB}{47,85,151}
\newcommand{\email}[1]{%
    \href{mailto:#1}{\textcolor{linkblue}{\texttt{#1}}}%
}

\makeatletter
\long\def\@makecaption#1#2{%
  \vskip\abovecaptionskip
  \small\setbox\@tempboxa\hbox{\textcolor{hunyuanblue}{\bfseries #1}\enspace\textcolor{bordergrey}{\textbar}\enspace#2}%
  \ifdim \wd\@tempboxa >\hsize
    \noindent \textcolor{hunyuanblue}{\bfseries #1}\enspace\textcolor{bordergrey}{\textbar}\enspace#2\par
  \else
    \hbox to\hsize{\hfil\box\@tempboxa\hfil}%
  \fi}
\makeatother

\hypersetup{
  colorlinks=true,
  linkcolor=hunyuanblue,
  citecolor=hunyuanblue,
  urlcolor=hunyuanblue,
}

\makeatletter
\def\section{\@startsiction{section}{1}{\z@}{-3ex plus 2pt minus 1pt}{5pt}
             {\large\bf\raggedright\color{hunyuanblue}}}
\def\subsection{\@startsection{subsection}{2}{\z@}{-2.5ex plus 2pt minus 1pt}{2.5pt}
                {\normalsize\bf\raggedright\color{hunyuanblue}}}
\makeatother

\fancypagestyle{plain}{%
  \fancyhf{}%
  \fancyfoot[C]{\thepage}%
}

\fancypagestyle{firststyle}{%
  \fancyhf{}%
  \fancyhead[L]{\raisebox{-18.5mm}[0pt][0pt]{\includegraphics[height=12mm]{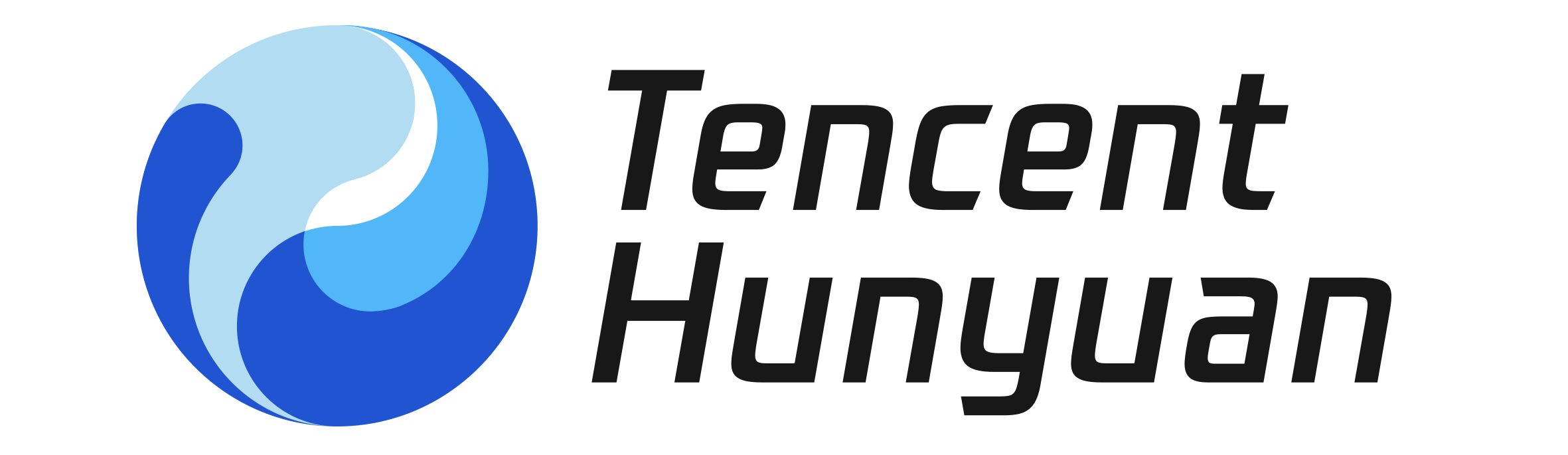}}}%
  \fancyfoot[C]{\thepage}%
}

\newcommand{\benchname}{Hy3DUniverse\xspace}

\definecolor{oursband}{RGB}{232,240,247}
\definecolor{softslate}{HTML}{F8FAFC}
\definecolor{bordergrey}{HTML}{CBD5E1}
\newenvironment{tableblock}[2][\linewidth]{%
  \centering
  \begin{minipage}{#1}
  \centering
  \setlength{\abovecaptionskip}{2pt}%
  \caption{\textbf{#2}}%
  \vspace{4pt}%
  \small
  \arrayrulecolor{black!57}%
  \setlength{\heavyrulewidth}{.53pt}%
  \setlength{\lightrulewidth}{.32pt}%
  \setlength{\cmidrulewidth}{.3pt}%
  \setlength{\aboverulesep}{2.2pt}%
  \setlength{\belowrulesep}{2.2pt}%
  \setlength{\tabcolsep}{5pt}%
  \renewcommand{\arraystretch}{1.06}%
}{%
  \arrayrulecolor{black}%
  \end{minipage}\par
}
\newcommand{\tabnote}[1]{%
  \par\vspace{3pt}%
  \parbox{\linewidth}{\footnotesize\RaggedRight #1}%
}

\newcounter{benchfinding}
\newcommand{\benchfinding}[1]{%
  \par\nopagebreak\refstepcounter{benchfinding}%
  \begin{tcolorbox}[enhanced,colframe=bordergrey,colback=abstractbg,
    boxrule=.4pt,arc=1.3mm,borderline west={2pt}{0pt}{hunyuanblue},
    boxsep=0pt,left=9pt,right=9pt,top=5pt,bottom=5pt,
    before skip=6pt,after skip=2pt]
  \textcolor{hunyuanblue}{\textbf{Finding~\thebenchfinding.}}\enspace\textbf{#1}
  \end{tcolorbox}
}

\definecolor{promptsystem}{HTML}{1E4A8F}
\definecolor{promptsystembg}{HTML}{F3F7FC}
\definecolor{prompttask}{HTML}{8A5A2B}
\definecolor{prompttaskbg}{HTML}{FBF7F1}
\lstdefinestyle{promptcode}{
  basicstyle=\ttfamily\fontsize{7.6}{8.9}\selectfont,
  breaklines=true,
  breakindent=0pt,
  breakatwhitespace=true,
  columns=fullflexible,
  keepspaces=true,
  showstringspaces=false,
  aboveskip=0pt,
  belowskip=0pt,
  literate={’}{'}1 {‘}{`}1 {—}{---}1 {–}{--}1
}
\newtcblisting{rubriccard}[1][Representative Rubric Excerpt]{
  enhanced,breakable,listing only,listing options={style=promptcode},
  title={#1},title after break={#1\ (continued)},
  fonttitle=\sffamily\bfseries\footnotesize,coltitle=white,
  colbacktitle=promptsystem,colback=promptsystembg,colframe=promptsystem,
  boxrule=0.45pt,leftrule=2.2pt,arc=1.4pt,outer arc=1.4pt,
  boxsep=0pt,left=6pt,right=5pt,top=4pt,bottom=4pt,
  toptitle=2.5pt,bottomtitle=2.5pt,
  before skip=7pt plus 1pt minus 1pt,after skip=8pt plus 1pt minus 1pt
}
\newcommand{\reslink}[3]{\href{#2}{#1\,{\small #3}}}

\hypersetup{pdftitle={\benchname{}: Benchmarking Coding Agents for 3D Creation}}

\definecolor{abstractbg}{HTML}{F0F7FC}
\definecolor{running}{HTML}{53687A}
\begin{document}

\thispagestyle{firststyle}
\vspace*{0.25cm}
{\color{hunyuanblue}\hrule height 0.6pt}
\vskip 6mm
{\centering
{\fontsize{19}{22}\selectfont\bfseries\benchname{}:\\[4pt]Benchmarking Coding Agents for 3D Creation\par}
\vskip 5mm
\textbf{Hunyuan Team, Tencent \qquad Tsinghua University}\\[4pt]
Full author list in \hyperref[sec:contributions]{Contributions}\\[7pt]
\reslink{\raisebox{-0.14em}{\tikz[draw=hunyuanblue,line width=.55pt]{
  \draw (0,0) circle (.45em) (0,0) ellipse (.21em and .45em) (-.45em,0) -- (.45em,0);
}}}{https://gpz12138.github.io/hy3duniverse/}{Project page}\par}
\vskip 5mm

\begin{tcolorbox}[
  colframe=abstractbg,colback=abstractbg,boxrule=0pt,arc=2mm,enhanced,
  top=12pt,bottom=12pt,left=15pt,right=15pt,width=\textwidth]
\fontsize{11.5}{14.8}\selectfont\textbf{Abstract.}\quad
We introduce \benchname to explore the current limits of 3D creation by coding agents. Across Blender, Three.js and Unreal Engine, the tasks cover \emph{Individual Assets}, \emph{Scene Composition} and \emph{Dynamic and Interactive Content}. They draw on six capabilities, from modelling geometry to coordinating motion and responding to user input. For each task, we design views and actions that reveal whether the result meets its requirements. We develop a unified evaluation framework that checks whether each submission runs correctly and assesses its content accuracy and visual quality. It combines automated tests with task-specific visual checks through a standardised rubric development process. Our experiments examine the strengths and weaknesses of leading coding agents across different types of 3D tasks. We report results on a 45-task subset of \benchname.
\end{tcolorbox}

\begin{figure}[!htbp]
\centering
\includegraphics[width=\linewidth]{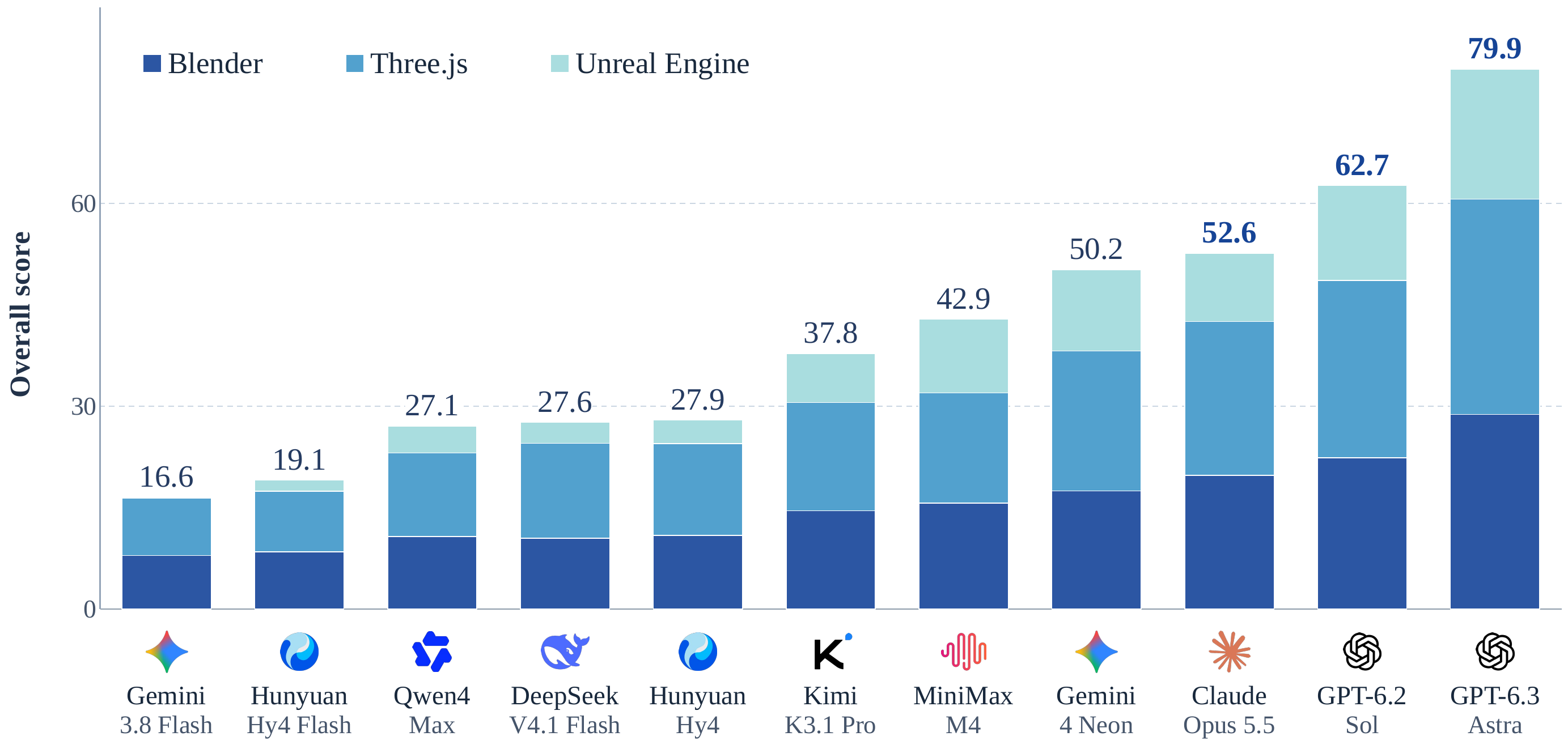}
\caption{\textbf{\benchname leaderboard.} Overall scores for 11 coding agents. Each segment shows the contribution of one environment to the mean task score~(\Cref{sec:exp-setup}). We evaluated the 1017 version of \mbox{DeepSeek V4.1 Flash}.}
\label{fig:leaderboard}
\end{figure}

\clearpage
\section{Introduction}
\label{sec:intro}

Coding agents can now write and run code to create 3D assets, assemble scenes and build interactive applications~\citep{hu2024scenecraft,sun20253d,yin2026vision,wu2026code2games}. A central question is what level of visual quality these agents can achieve while meeting detailed requirements for geometry and behaviour. A task description may specify the parts of an object, their arrangement or how they should move together. It can also leave decisions about materials, lighting and composition to the agent. These choices can lead to substantial differences in visual quality among submissions that meet the same requirements. We introduce \benchname to assess both adherence to task requirements and visual quality in Blender, Three.js and Unreal Engine.

\begin{figure}[!t]
\centering
\includegraphics[width=\linewidth]{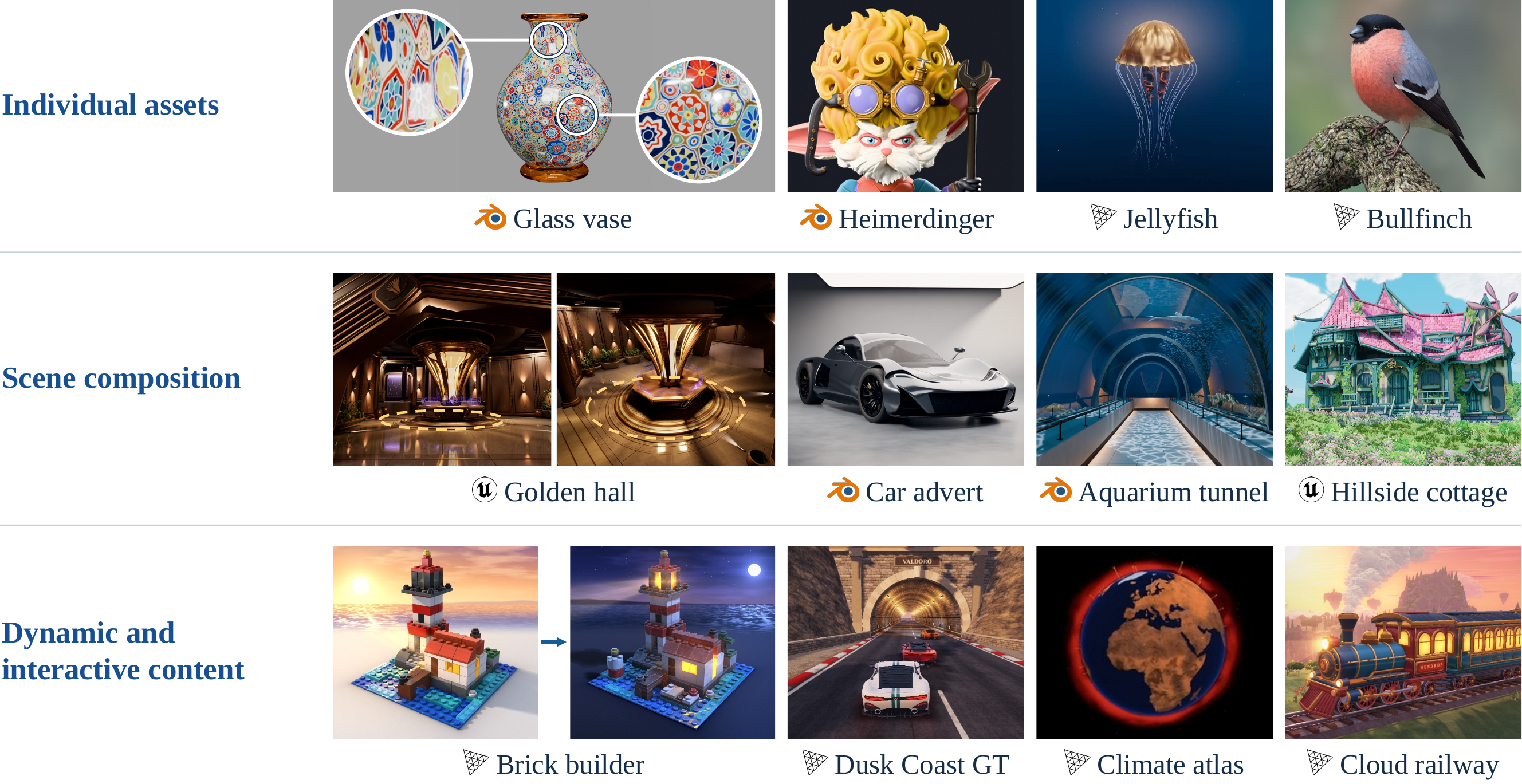}
\caption{\textbf{Examples from the wider task collection.} The insets magnify the floral pattern on the vase. Dashed outlines mark the same steps in both views of the hall. The brick lighthouse appears at sunset in step~14 and at night in step~15. The icons denote Blender, Three.js (wireframe triangle) and Unreal Engine.}
\label{fig:teaser}
\end{figure}

We group tasks into three families by creation goal~(\Cref{fig:teaser}). For \emph{Individual Assets}, we inspect the shape and surface of a subject from several angles and follow the movement of its parts when it is animated. For \emph{Scene Composition}, we inspect several viewpoints to check the scale and arrangement of objects, including those obscured in the main view. For \emph{Dynamic and Interactive Content}, we capture sequences of frames and replay user actions to check how the visible result changes with time and input. We pair each requirement with a view or action that can expose a failure, then combine automated tests with task-specific visual checks.

Tasks with different goals often draw on the same capabilities, and a single task can require several. To capture this overlap, we group common requirements in task descriptions and rubrics into six capabilities~(\Cref{sec:capabilities}). We compare agents across task families and examine which requirements they struggle to meet together. This analysis highlights strengths and weaknesses that an overall score can obscure.

\Needspace{8\baselineskip}
\section{Benchmark Design}
\label{sec:benchmark}

The 45 tasks span three \emph{domains}. We chose Blender for modelling and rendering, Three.js for browser-based 3D graphics and Unreal Engine for real-time scene production. A task's domain is the software environment in which the final work runs or is rendered~(\Cref{app:gallery}). We group tasks into three \emph{task families} according to their primary creation goals. We identify six \emph{capabilities} from common requirements in task descriptions and rubrics. A single task can require several capabilities, and the same capability can recur across task families.

\subsection{Task Formulation}
\label{sec:benchmark-formulation}

The resources available to an agent determine which parts of a 3D work it must create. An agent assembling a scene from a library of models decides where to place each object, whereas an agent working from scratch must also model the objects. We therefore specify both the intended result and the conditions under which the agent produces it. We represent each task $q$ as
\begin{equation}
  q = \bigl(e_q,\, \mathcal{I}_q,\, \mathcal{R}_q,\, \mathcal{C}_q,\, B_q\bigr),
  \label{eq:task-tuple}
\end{equation}
where $e_q$ is the target environment, $\mathcal{I}_q$ the instructions and supplied inputs, $\mathcal{R}_q$ the available resources and rules for their use, $\mathcal{C}_q$ the submission requirements and $B_q$ the time budget. We hold these conditions fixed across agents on the same task.

During an attempt, the agent can run its code, inspect the result and revise its work within $B_q$. We score the final submission $y_q$ using the files and interfaces specified in $\mathcal{C}_q$. We use execution records to trace how agents implement and revise their work~(\Cref{sec:exp-workflows,sec:exp-analysis}).

\subsection{Task Construction}
\label{sec:benchmark-qc}

We draw on written descriptions, reference images or 3D assets to define what the agent must create. We then choose the inputs and decide which resources the agent may use. The task instructions specify the required features and behaviours while leaving other design choices open.

\begin{figure}[!htbp]
\centering
\includegraphics[width=\linewidth]{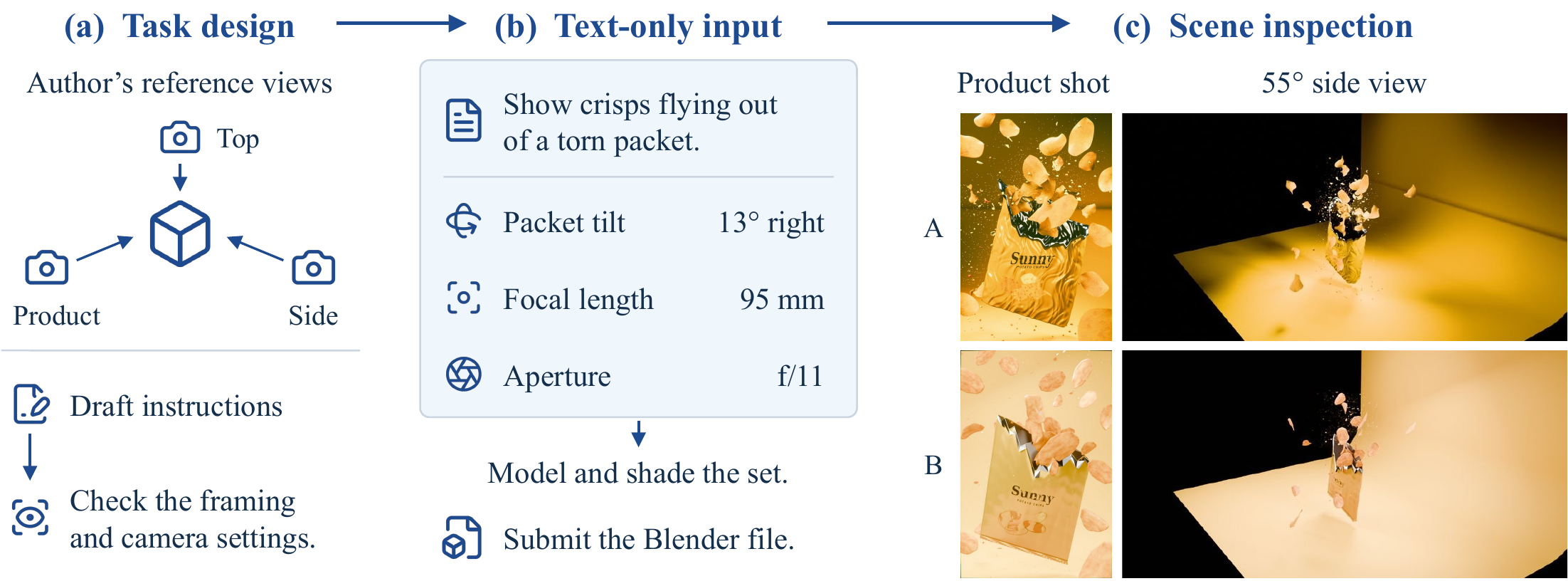}
\caption{\textbf{Constructing a text-only Blender task.} We use three reference views to write the instructions. The agent receives only the text. Each row in (c) shows one submission. The product shot is scored. A second view, rendered about $55^\circ$ to the side with compositing disabled, illustrates the set.}
\label{fig:task-construction}
\end{figure}

To determine what the agent must submit, we identify the views or actions needed to verify each requirement~\mbox{(\Cref{fig:task-construction})}. We check feasibility by inspecting trial renders and, where applicable, replaying user actions. We then clarify ambiguous instructions, revise tests that miss the intended behaviour and repeat the affected checks.

\subsection{Task Families}
\label{sec:task-coverage}

The three task families in \benchname{} are \emph{Individual Assets}, \emph{Scene Composition} and \emph{Dynamic and Interactive Content}~\mbox{(\Cref{tab:bench-stats})}. We assign each task to one family based on its primary creation goal.

\begin{table}[!htbp]
\begin{tableblock}{Task families by target environment.}
\label{tab:bench-stats}
\setlength{\tabcolsep}{3pt}
\renewcommand{\arraystretch}{1.10}
\begin{tabular*}{\linewidth}{@{\extracolsep{\fill}}lrrrr@{}}
\toprule
\textbf{Task family} & \textbf{Blender} & \textbf{Three.js} & \textbf{Unreal Engine} & \textbf{Total}\\
\midrule
Individual assets & 2 & 2 & 0 & 4\\
Scene composition & 13 & 3 & 10 & 26\\
Dynamic and interactive content & 0 & 15 & 0 & 15\\
\midrule
\textbf{Total} & \textbf{15} & \textbf{20} & \textbf{10} & \textbf{45}\\
\bottomrule
\end{tabular*}
\tabnote{Three.js contributes two individual objects (OBJECT) and three scenes (SCENE). Its other 15 tasks comprise three games (GAME) and two tasks each in visual effects (VFX), animated shorts (ANIM), simulations (SIM), websites (WEB), applications (APP) and data visualisation (VIS).}
\end{tableblock}
\end{table}

\FloatBarrier
\Needspace{8\baselineskip}
\subsubsection{Individual Assets}
\label{sec:family-assets}

The four asset tasks assess how accurately agents reproduce a subject's proportions, the arrangement of its parts and the appearance of its materials. The two Blender tasks ask agents to model stylised characters from written descriptions of their build, clothing and accessories. In the two Three.js tasks, agents recreate a bullfinch or a plush penguin from reference images and show how the bird moves or the toy deforms.

\subsubsection{Scene Composition}
\label{sec:family-scenes}

\emph{Scene Composition} is the only family that spans all three domains. The 26 tasks assess how well agents establish the relative scale and positions of objects and use materials and lighting to convey depth. The 13 Blender tasks cover six natural landscapes, five architectural scenes and two product advertisements. The advertisements belong to this family because agents must build and light the entire set around the product. In Three.js, agents build a space station, a church interior and a tram carriage. The layout of each scene must remain consistent as users change viewpoints.

In the ten Unreal Engine tasks, the inputs determine which aspects of the layout agents must design. With a reference image, agents must match the original view and build the parts of the scene visible from other angles. With a written description, they must choose and place objects to show how a location has changed over time. In the two tasks with asset libraries, agents select models and assemble them at the specified scale.

\subsubsection{Dynamic and Interactive Content}
\label{sec:family-dynamic}

The 15 Three.js tasks in this family assess how well agents coordinate motion in a scene with scripted events or user actions. In the two visual effects sequences and two animated shorts, agents follow a prescribed timeline and move the camera to show each event as it unfolds.

The other 11 tasks test whether user actions produce the required changes in the scene. In the three games, agents implement rules for steering, collisions and route selection. The two simulations let users redirect light by adjusting optical components or stretch fabric to see how it deforms. Websites, applications and data visualisations must update the 3D view as users navigate, change settings or select data.

\subsection{Capabilities Across Task Families}
\label{sec:capabilities}

Each task belongs to one family and may require several capabilities. We identified six capabilities by grouping common requirements in task descriptions and rubrics according to what the agent must control. \emph{Interaction} covers task-specific responses to user input, including changes of viewpoint. We treat the first-person controls shared by all Unreal Engine tasks as part of scene inspection. Within a task family, coverage is the proportion of tasks that require a given capability. We count each required capability once per task, regardless of how many rubric items address it.

\begin{figure}[!t]
\centering
\includegraphics[width=\linewidth]{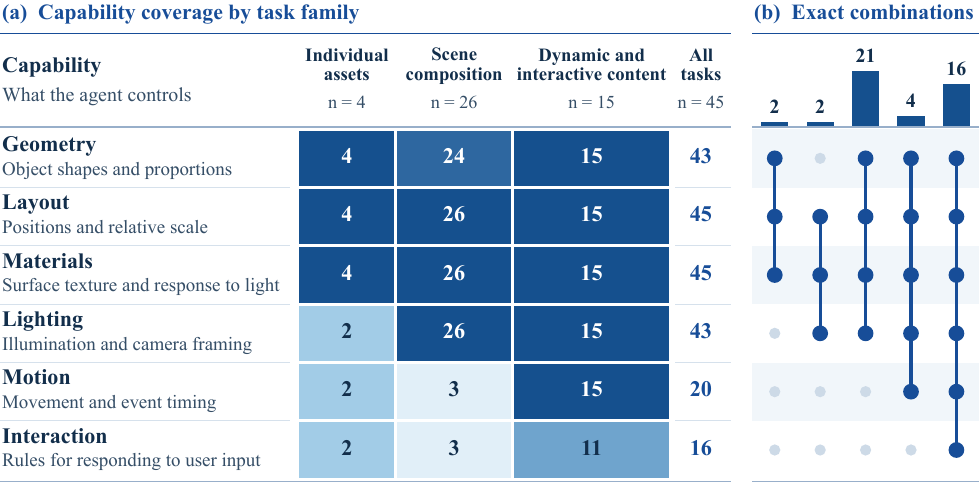}
\caption{\textbf{Capabilities required by the 45 tasks.} \textbf{(a)}~Each task counts once per required capability. Numbers give task counts and shading shows the proportion within each family. \textbf{(b)}~In each column, the connected dots identify a set of capabilities. The bar shows how many tasks require exactly that set.}
\label{fig:capability-coverage}
\end{figure}

All three task families cover all six capabilities, but the combinations vary within each family. Only \emph{Layout} and \emph{Materials} are common to all 45 tasks~\mbox{(\Cref{fig:capability-coverage}a)}. In 41 tasks, including all 20 that require \emph{Motion}, agents also control \emph{Geometry} and \emph{Lighting}~\mbox{(\Cref{fig:capability-coverage}b)}. A quarter of those 20 tasks belong to \emph{Individual Assets} or \emph{Scene Composition}.

\FloatBarrier

\Needspace{10\baselineskip}
\section{Evaluation Methodology}
\label{sec:eval}

Each task has a rubric that defines what to assess and a capture plan that specifies how to collect evidence for each rubric item. In all three environments, we assess content accuracy and visual quality \emph{pointwise}, one submission at a time. We record the decision on each item to identify which requirements an agent satisfies together.

\Needspace{9\baselineskip}
\subsection{From Task Requirements to Rubrics}
\label{sec:eval-construction}

We derive the rubric items for \emph{content accuracy} from the task instructions and any supplied references~(\Cref{app:prompt-examples}). Depending on the requirement, we use automated tests, visual checks or both. A separate set of items assesses \emph{visual quality}, or how well the agent realises its design. Both sets allow for the design choices left to the agent.

\begin{figure}[!htbp]
\centering
\includegraphics[width=\linewidth]{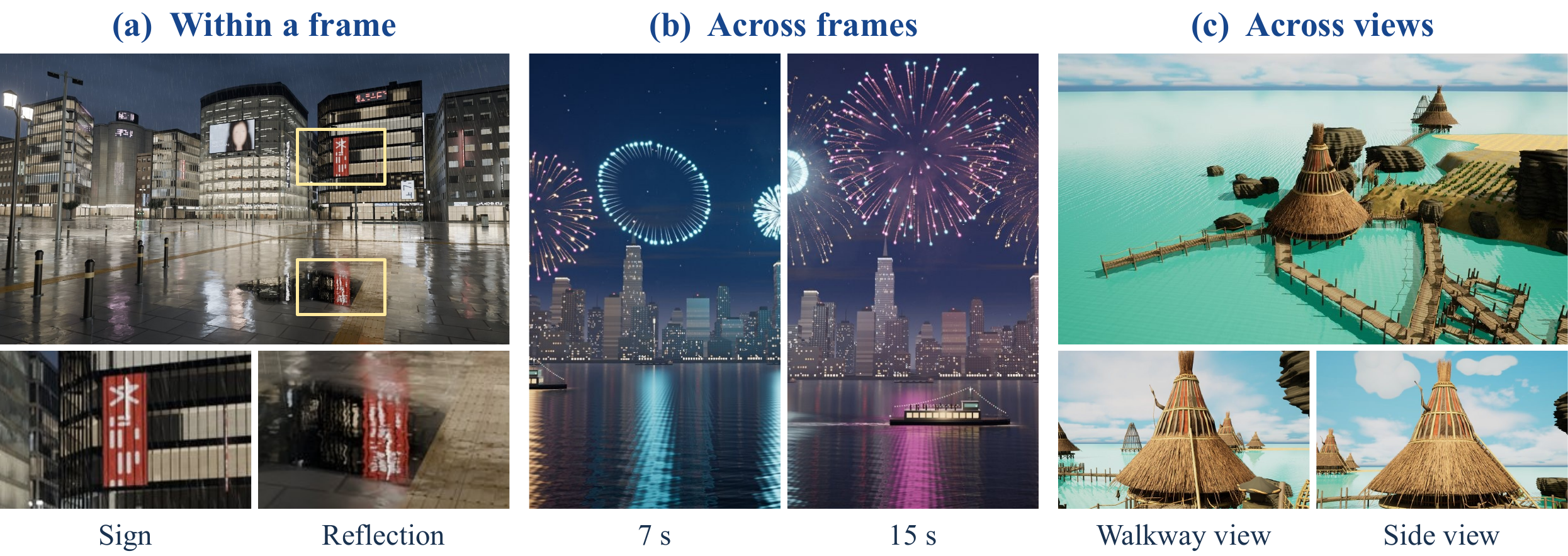}
\caption{\textbf{Visual consistency within a submission.} \textbf{(a)}~In Blender, at least three reflected colours must match their light sources. The red sign illustrates one match. \textbf{(b)}~In Three.js, the fireworks and their reflections change from cyan to pink. The rubric assesses them separately. \textbf{(c)}~In Unreal Engine, we assess the contrast between brown thatch and blue-green water across four views (three shown).}
\label{fig:bench-dist}
\end{figure}

We adapt existing items and write new ones for task-specific requirements. For each item, we define the conditions for passing and identify potential failures. The capture plan specifies the measurements, views, actions and sampling times needed to detect each failure~\mbox{(\Cref{tab:inspection-design})}. Visual checks may compare elements within a frame, track changes over time or assess consistency across views~\mbox{(\Cref{fig:bench-dist})}.

\begin{table}[!htbp]
\begin{tableblock}{Tests and observations that reveal potential failures.}
\label{tab:inspection-design}
\begin{tabularx}{\linewidth}{@{}>{\raggedright\arraybackslash}p{.177\linewidth}>{\raggedright\arraybackslash}X>{\raggedright\arraybackslash}X@{}}
\toprule
\textbf{Task} & \textbf{Potential failure} & \textbf{Test or observation}\\
\midrule
Product shot\newline\footnotesize\color{black!70} Blender & A flat backdrop looks like a complete set from the front. & Inspect the set during task design from about $55^\circ$ to the side with compositing disabled.\\
\addlinespace[4pt]
Forest tram\newline\footnotesize\color{black!70} Three.js & The handles move rigidly with the carriage. & Check that a handle swings about a fixed pivot across at least three frames.\\
\addlinespace[4pt]
Coastal race\newline\footnotesize\color{black!70} Three.js & A car crosses a barrier before a reset returns it to the road. & Steer towards the barrier and inspect the car's path before any reset.\\
\addlinespace[4pt]
Gorge bridge\newline\footnotesize\color{black!70} Unreal Engine & The bridge appears too wide or the gorge too shallow. & Use the storehouse doorway to judge the span and the drop below the bridge.\\
\bottomrule
\end{tabularx}
\end{tableblock}
\end{table}

\begin{table}[!t]
\begin{tableblock}{Rubric items by environment and type.}
\label{tab:track-eval-map}
\setlength{\tabcolsep}{3pt}
\begin{tabular*}{\linewidth}{@{\extracolsep{\fill}}lrrrrrrr@{}}
\toprule
\textbf{Environment} & \textbf{Tasks} & \textbf{Content} & \textbf{Visual} & \textbf{Gates} & \textbf{Penalties} & \textbf{Total} & \textbf{Range per task}\\
\midrule
Blender & 15 & 984 & 721 & 34 & 82 & 1,821 & 20--267\\
Three.js & 20 & 549 & 390 & 102 & 323 & 1,364 & 41--131\\
Unreal Engine & 10 & 95 & 93 & 65 & 51 & 304 & 25--36\\
\midrule
\textbf{All environments} & \textbf{45} & \textbf{1,628} & \textbf{1,204} & \textbf{201} & \textbf{456} & \textbf{3,489} & \textbf{20--267}\\
\bottomrule
\end{tabular*}
\tabnote{The range covers all four item types. Counts exclude two unscored observations in Blender.}
\end{tableblock}
\end{table}

\FloatBarrier
Across the 45 tasks, 2,832 of the 3,489 rubric items assess content accuracy or visual quality~\mbox{(\Cref{tab:track-eval-map})}. The remaining items define prerequisites for scoring (gates) or specify penalties for defects. Each content or visual quality item receives one binary decision across all its tests and views~\mbox{(\Cref{app:inventory})}.

\subsection{Rubric Calibration and Revision}
\label{sec:eval-calibration}
\label{sec:eval-pipeline}

\begin{figure}[!htbp]
\centering
\includegraphics[width=\linewidth]{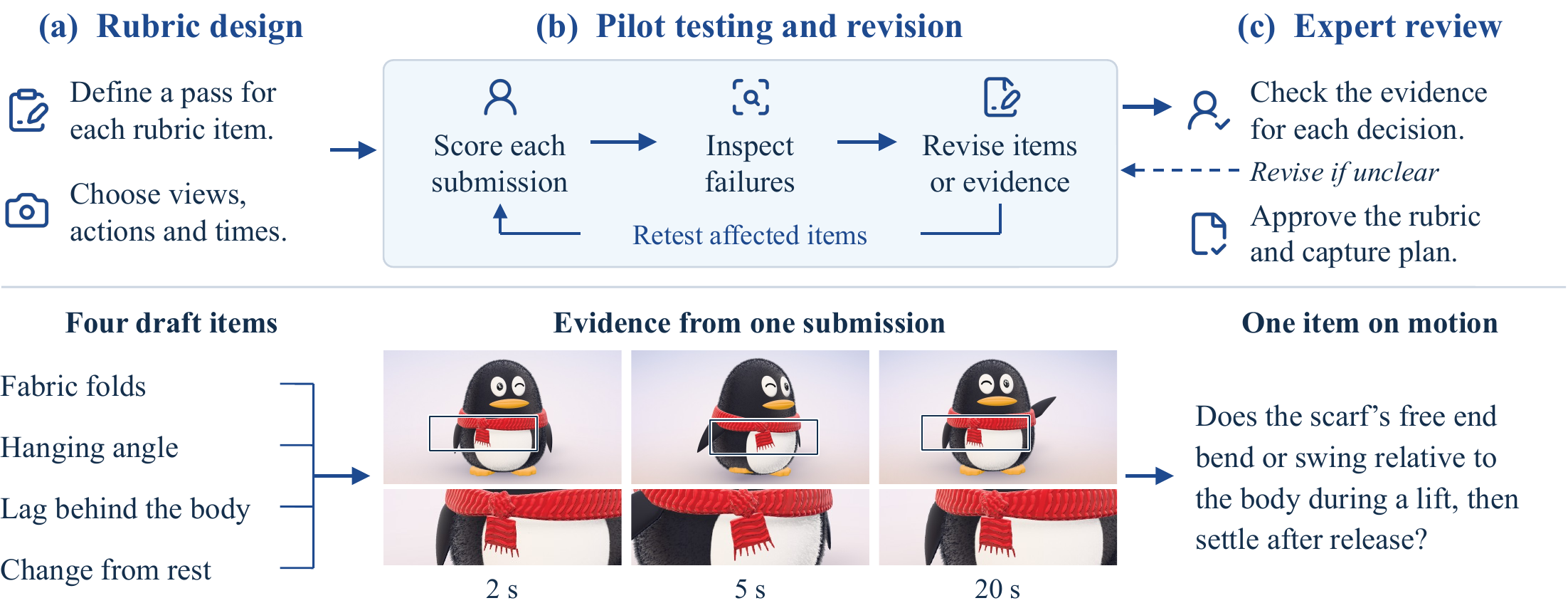}
\caption{\textbf{Rubric development and review.} In the Three.js penguin task, we merged four draft items into one. It asks whether the scarf moves relative to the body during a lift and settles after release.}
\label{fig:pipeline}
\end{figure}

We check that the planned evidence distinguishes a pass from a failure, then score anonymised pilot submissions individually~\mbox{(\Cref{fig:pipeline})}. We review items that fail together and merge only those assessing the same requirement. If the evidence is inconclusive, we revise the test or capture plan~\mbox{(\Cref{app:rubric-qa})}.

\FloatBarrier
We repeat only the affected checks on the same pilot submissions. A 3D expert reviews the rubric and supporting evidence, returning ambiguous items for revision and retesting. If we revise a rubric or capture plan after approval, we reassess the affected items for all agents on that task.

\subsection{Pointwise Evaluation}
\label{sec:eval-evidence}

The evaluator applies the approved rubric to one anonymised submission at a time. It runs the automated tests and collects the files, measurements and rendered views specified in the capture plan~\mbox{(\Cref{app:gallery})}. A vision--language model judges the visual items using the relevant parts of the rubric, the evidence from that submission and any references specified by the task.

\begin{figure}[!t]
\centering
\includegraphics[width=\linewidth]{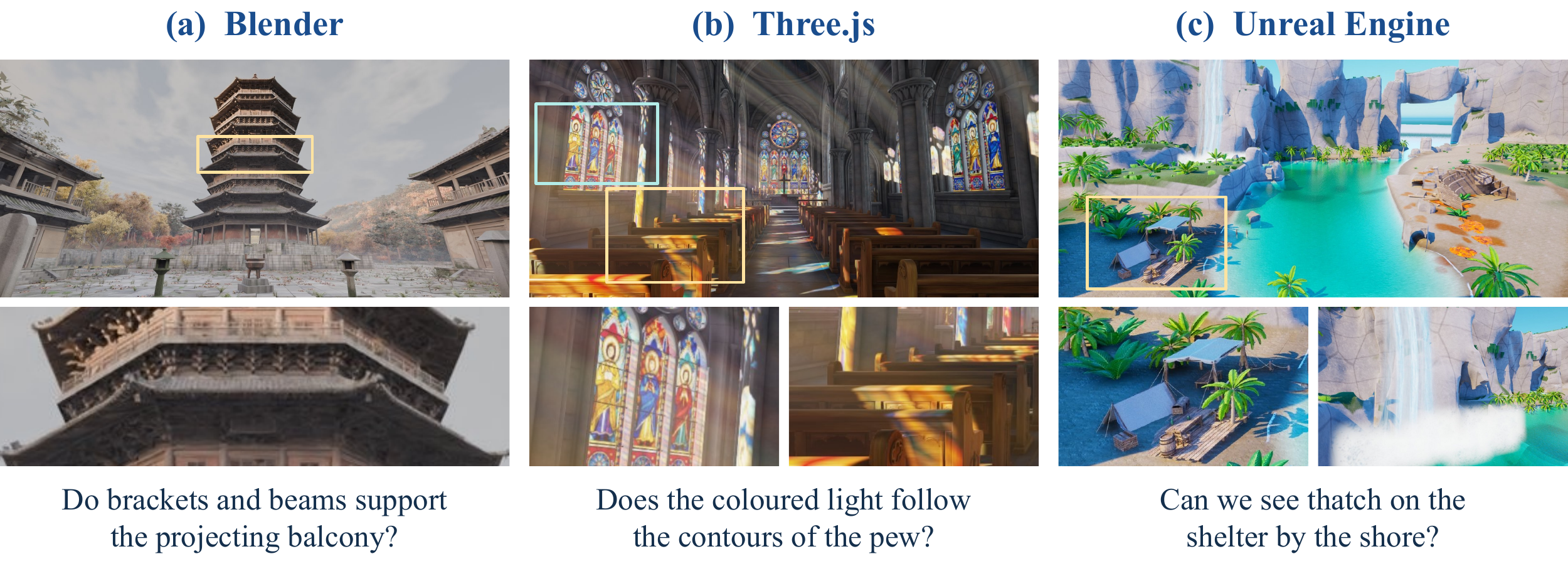}
\caption{\textbf{Visual evidence for pointwise evaluation.} \textbf{(a)}~We use the same view to check whether brackets and beams support the balcony (content accuracy) and whether the dense band of brackets contrasts with the widely spaced columns (visual quality). \textbf{(b)}~A still frame shows how light falls on the pew. Across six frames from a fixed camera, we track a patch of sunlight and a corresponding change in a shadow, reflection or indirect light. \textbf{(c)}~The main view must show the palms, thatched shelter and pier together on the left shore. In the close-up, we check whether the cliff is visible through thinner layers of falling water.}
\label{fig:pointwise-scoring}
\end{figure}

\Needspace{6\baselineskip}
The judge can assess several rubric items in one request when they refer to the same view~\mbox{(\Cref{fig:pointwise-scoring})}. A single item may also require several views or a sequence of frames. The judge examines these images together, using camera labels and timestamps to follow the same detail across viewpoints or over time. Each valid content or visual quality item receives one binary decision.

\subsection{Scoring a Submission}
\label{sec:eval-contract}

If a submission $y_q$ fails any applicable prerequisite, then $G(y_q)=0$ and the submission scores zero. For eligible submissions ($G(y_q)=1$), content accuracy and visual quality each contribute up to 50 points~\mbox{(\Cref{app:public-showcase})}. In 42 tasks, valid items within a component carry equal weight. The other three rubrics assign different weights to items or groups of items~\mbox{(\Cref{app:inventory})}.

If the evaluator fails to collect evidence or return a decision, we repeat the affected check. We exclude items marked as unmeasured or inapplicable. Let $\mathcal{J}_{q,p}(y_q)$ contain the items with valid decisions for component $p$. For each such item, $c_i(y_q)$ is 1 for a pass and 0 for a failure, and $w_i(y_q)$ is its share of the component weight. The shares sum to one within each component. The component score is
\begin{equation}
  S_p(y_q)=50\sum_{i\in\mathcal{J}_{q,p}(y_q)} w_i(y_q)\,c_i(y_q),
  \qquad p\in\{\mathrm{cont},\mathrm{vis}\}.
  \label{eq:subscores}
\end{equation}

\Needspace{8\baselineskip}
We add the two component scores and deduct the penalty for each distinct defect once. When the rubric specifies several penalty levels, the severity of the defect determines which level applies. Let $D(y_q)$ denote the sum of the penalties, including those for independently verified defects. With a maximum deduction of $D_{\max}=40$ points and a minimum score of zero, the final score is
\begin{equation}
  S(y_q)=
  \begin{cases}
    0, & G(y_q)=0,\\[2pt]
    \max\!\left\{0,\,S_{\mathrm{cont}}(y_q)+S_{\mathrm{vis}}(y_q)-\min\!\left(D(y_q),D_{\max}\right)\right\}, & G(y_q)=1.
  \end{cases}
  \label{eq:total-score}
\end{equation}

\FloatBarrier
\Needspace{14\baselineskip}
\section{Benchmark Experiments}
\label{sec:experiments}

\subsection{Experimental Setup}
\label{sec:exp-setup}

We evaluate 11 coding agents on the same set $\mathcal{Q}$ of 45 tasks in \benchname. On each task, all agents receive the same instructions and inputs. They can inspect and revise their work in one attempt without seeing the rubric or scoring code. We score each final submission using \Cref{eq:total-score} and average all 45 task scores, including zeros. In \Cref{fig:leaderboard}, each segment shows the contribution $C_k(\pi)$ of the tasks $\mathcal{Q}_k$ in domain~$k$ to the overall score of agent~$\pi$.
\begin{equation}
  S_{\mathrm{overall}}(\pi) = \frac{1}{45}\sum_{q\in\mathcal{Q}} S(y_{\pi,q}) = \sum_{k=1}^{3} C_k(\pi),
  \qquad
  C_k(\pi) = \frac{1}{45}\sum_{q\in\mathcal{Q}_k} S(y_{\pi,q}).
  \label{eq:full-index}
\end{equation}

\subsection{Overall Performance}
\label{sec:exp-main}
\label{sec:exp-rankings}

\mbox{GPT-6.3 Astra} and \mbox{GPT-6.2 Sol} rank first and second, respectively, in all three domains~(\Cref{tab:main-leaderboard}). Astra scores 79.86 overall, 17.20 points ahead of Sol. Visual quality accounts for 8.70 points of this gap. Astra scores 6.86 points higher on content accuracy and incurs 1.64 fewer penalty points. \Cref{app:ranking-stability,app:matched-content} examine ranking stability and variation in visual quality among submissions with identical content judgements.

\begin{table}[!htbp]
\begin{tableblock}{Mean scores by domain and task family.}
\label{tab:main-leaderboard}
\setlength{\tabcolsep}{2.4pt}
\renewcommand{\arraystretch}{1.09}
\newcommand{\scorehead}[2]{\begingroup\renewcommand{\arraystretch}{.97}\begin{tabular}{@{}c@{}}#1\\#2\end{tabular}\endgroup}
\begin{tabular*}{\linewidth}{@{\extracolsep{\fill}}l*{6}{c}>{\columncolor{oursband}[5pt][4pt]}r@{\hspace{4pt}}}
\toprule
\multirow{3}{*}{\textbf{Agent}} & \multicolumn{3}{c}{\textbf{Domain}} & \multicolumn{3}{c}{\textbf{Task family}} & \multicolumn{1}{c@{\hspace{4pt}}}{\multirow{3}{*}{\textbf{Overall}}}\\
\cmidrule(lr){2-4}\cmidrule(lr){5-7}
& Blender & Three.js & \scorehead{Unreal}{Engine} & \scorehead{Individual}{assets} & \scorehead{Scene}{composition} & \scorehead{Dynamic and}{interactive content} & \multicolumn{1}{c}{}\\
\midrule
GPT-6.3 Astra & 86.37 & 71.62 & 86.57 & 81.94 & 84.97 & 70.44 & \textbf{79.86} \\
GPT-6.2 Sol & 67.07 & 59.10 & 63.15 & 66.22 & 64.05 & 59.29 & \textbf{62.66} \\
Claude Opus~5.5 & 59.31 & 51.19 & 45.55 & 53.68 & 53.37 & 51.11 & \textbf{52.64} \\
Gemini 4 Neon & 52.48 & 46.55 & 54.14 & 60.40 & 51.55 & 45.19 & \textbf{50.21} \\
MiniMax M4 & 47.06 & 36.68 & 48.93 & 43.46 & 47.25 & 35.09 & \textbf{42.86} \\
Kimi K3.1 Pro & 43.57 & 36.09 & 32.58 & 40.95 & 38.94 & 34.99 & \textbf{37.80} \\
Hunyuan Hy4 & 32.63 & 30.63 & 15.49 & 31.35 & 26.00 & 30.36 & \textbf{27.93} \\
DeepSeek V4.1 Flash & 31.46 & 31.58 & 13.99 & 31.18 & 24.30 & 32.46 & \textbf{27.63} \\
Qwen4 Max & 32.13 & 27.83 & 18.03 & 32.38 & 24.49 & 30.17 & \textbf{27.09} \\
Hunyuan Hy4 Flash & 25.35 & 20.18 & 7.42 & 17.55 & 18.09 & 21.16 & \textbf{19.07} \\
Gemini 3.8 Flash & 23.72 & 19.22 & 0.45 & 24.24 & 14.50 & 18.05 & \textbf{16.55} \\
\bottomrule
\end{tabular*}
\tabnote{Scores are out of 100. Domains and task families group the same 45 tasks. We compute differences before rounding.}
\end{tableblock}
\end{table}

\subsection{RQ1. What distinguishes higher-scoring agents in the 3D creation process?}
\label{sec:exp-workflows}

For each domain, we ranked agents by their mean score across tasks in the other two domains and compared the top three with the rest~(\Cref{app:trace-sample}). To match a reference view, higher-scoring agents more often used camera geometry to map landmarks between the 3D scene and the image. When placing objects, they more often set each object's height from its lowest point after rotation and scaling. Scenes with this height adjustment were less likely to trigger warnings about floating objects, even after we accounted for differences between tasks and agents. The association was less consistent for visible contact shadows~(\Cref{tab:placement-checks}).

A user action also gives agents a target for testing. A control can respond to a click while the application still returns the previous value. Among submissions that returned the correct data, higher-scoring agents more often checked the value against the one expected for the new selection.

\benchfinding{Higher-scoring agents more often translated task requirements into measurable targets that guided both implementation and verification.}

\subsection{RQ2. When do performance gaps emerge, and do revisions close them?}
\label{sec:exp-analysis}

We compared how two agents revised the layout of the same two landscapes~(\Cref{app:revisions}). In the early overhead views, the higher-scoring agent had already spread trees across more of each scene. Foliage grew denser in both versions, but gaps between groups of trees persisted in the other agent's scenes. In a separate comparison, both agents enabled shadows in an animation, but only the higher-scoring agent initially accounted for objects blocking direct light. The other agent later sharpened outlines without correcting the lighting on shaded surfaces.

We compared successive previews to distinguish improvements to the initial design from repairs that restored earlier work. An agent trying to match a reference character first changed the colour of the joins between the body and feet. Seeing that they still protruded, the agent recognised that the body was too narrow at the base and widened it to meet the feet directly. In another scene, an attempt to reduce glare left the image almost black. Restoring the previous exposure brought back both the scene and the glare~(\Cref{tab:revision-evidence}).

\benchfinding{The gaps in layout and lighting appeared early and persisted through revision. An edit could restore a working preview and leave the original flaw intact.}

\subsection{RQ3. Why do agents struggle to combine capabilities they demonstrate individually?}
\label{sec:exp-capabilities}

We used the six capabilities in \Cref{sec:capabilities} to compare tasks where the same agent met similar requirements~(\Cref{app:joint-decisions}). In a visualisation, a user's selection (\emph{Interaction}) should update the colours and the label together. One agent linked the colours to the selection and the label to the playback schedule. The two agreed during automatic playback. When the user overrode the schedule, only the colours changed.

\begin{figure}[!t]
\centering
\includegraphics[width=\linewidth]{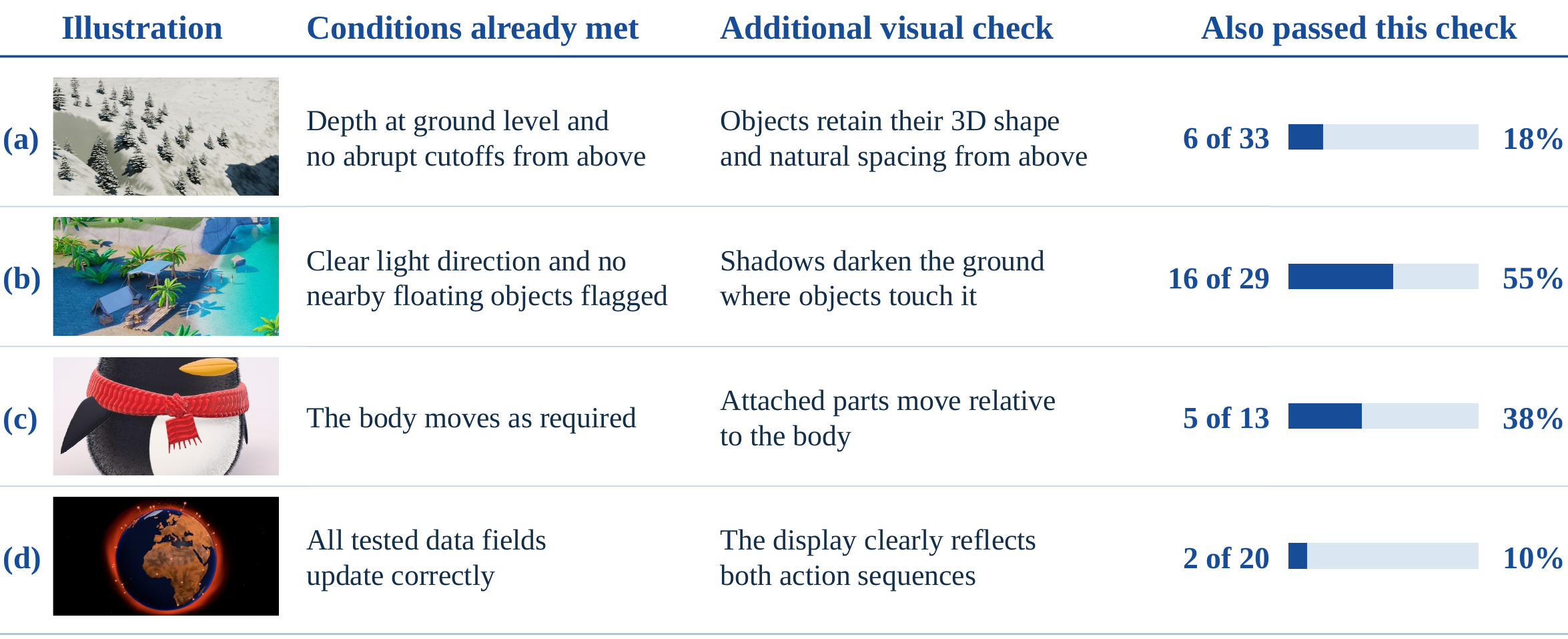}
\caption{\textbf{Visual checks within each submission.} Among submissions that met the conditions on the left, each bar shows the proportion that also passed the additional check. Rows (a) and (b) cover overlapping sets of Blender landscapes. The illustrations come from the wider collection. \Cref{app:joint-decisions} compares submissions by the same agent across tasks.}
\label{fig:joint-requirements}
\end{figure}

An object's shape (\emph{Geometry}) and position (\emph{Layout}) determine where it touches the ground. How its surface (\emph{Materials}) responds to light (\emph{Lighting}) helps viewers see that contact. One agent adjusted object heights in two scenes. In the first, shadows faded gradually from the points of contact. In the second, they merged with the shaded sides of objects~(\Cref{fig:joint-requirements}b). For another agent, contact shadows were clear only in the second scene.

\Needspace{7\baselineskip}
The distinction between a local change and its visible effect also matters for \emph{Motion}. One agent produced the required body motion in two interactive object tasks~(\Cref{fig:joint-requirements}c). In one, an attached part visibly swung relative to the body. In the other, the agent measured movement at the tips relative to the body, but the frames did not clearly show it in all the required regions. Even when inspecting a render, an agent could spot a local improvement and overlook the same defect elsewhere~(\Cref{app:joint-decisions}).

\benchfinding{Components can fall out of sync when they follow different inputs. Agents can also verify a local change and miss how it appears in context.}

\subsection{RQ4. What limits the visual quality of leading agents' work?}
\label{sec:exp-visual-detail}

\begin{figure}[!t]
\centering
\includegraphics[width=\linewidth]{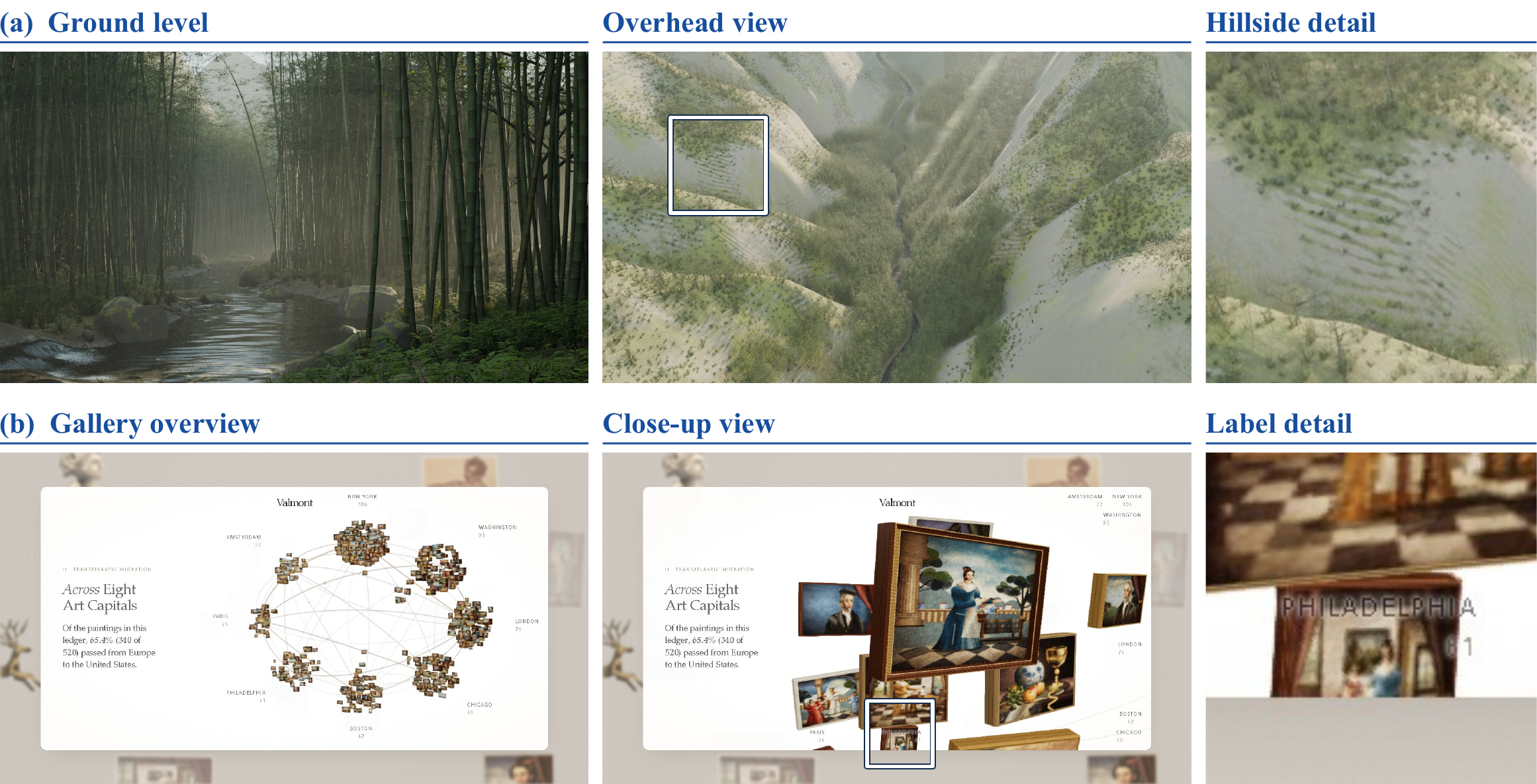}
\caption{\textbf{The same scene from two viewpoints.} Each row shows one submission. The right column enlarges the marked area. \textbf{(a)} Seen from above, shrubs form parallel bands on the hillside. \textbf{(b)} In the gallery close-up, the Philadelphia label lies over a painting.}
\label{fig:visual-detail}
\end{figure}

We compared different views of the same 3D scenes created by the three highest-ranked agents in \Cref{tab:main-leaderboard}. The landscapes often looked convincing from the ground. Overhead views showed more of the vegetation at once, making repeated shapes and regular spacing easier to spot~(\Cref{fig:visual-detail}a). In another scene, the agent built a forest by scaling and rotating copies of tree models~(\Cref{app:visual-detail}). The crowns retained similar rounded outlines, giving the canopy a repetitive appearance from above.

\Needspace{8\baselineskip}
In interactive visualisations, we found that agents could identify and correct local visual problems while struggling to maintain the overall composition. In the gallery shown in \Cref{fig:visual-detail}b, the agent recognised overlapping text in its previews and adjusted the camera angle. In the revised close-up, the description on the left was easy to read, yet several city labels crowded the edge of the frame and one overlapped a painting.

\benchfinding{Leading agents can create striking individual views but have limited control over the visual quality of the 3D scene as a whole.}

\FloatBarrier
\Needspace{8\baselineskip}
\section{Related Work}
\label{sec:related}

A rendered view shows how a scene looks, a project file gives access to its geometry, and running an application reveals how it responds to input. \Cref{tab:related-compare} compares the evidence used in 3D creation benchmarks.

\begin{table}[!htbp]
\begin{tableblock}{Examples of the evidence used to evaluate 3D creation.}
\label{tab:related-compare}
\footnotesize
\renewcommand{\arraystretch}{1}
\begin{tabularx}{\linewidth}{@{}>{\raggedright\arraybackslash}p{3.65cm}>{\raggedright\arraybackslash}p{4.8cm}>{\raggedright\arraybackslash}X@{}}
\toprule
\textbf{Benchmark} & \textbf{Work evaluated} & \textbf{How the work is assessed} \\
\midrule
3DCodeBench\newline \citep{gao20263dcodebench} & Procedural models from text or images & Human preferences over the generated models \\
\addlinespace[3pt]
SceneActBench\newline \citep{zhao2026sceneactbench} & Actions on a scene given visual observations & Geometric comparison with a hidden target \\
\addlinespace[3pt]
BlenderWorld\newline \citep{fang2026blenderworld} & Blender projects based on production requirements & Binary criteria and visual quality judgements across rendered views \\
\addlinespace[3pt]
WorldCoder-Bench\newline \citep{lu2026worldcoder} & Interactive Three.js worlds & Runtime checks on states and transitions in a browser \\
\addlinespace[3pt]
Code4Scene\newline \citep{ye2026code4scene} & Construction and editing in Unreal Engine & Checks on the engine's scene data, including spatial relations \\
\addlinespace[3pt]
Frontier3DBench\newline \citep{lin2026frontier3dbench} & Objects, scenes and interactive worlds & Rendered views, structural checks and tests of behaviour \\
\midrule
\benchname & Individual assets\newline Scene composition\newline Dynamic and interactive content & Automated tests and visual checks, with separate scores for content accuracy and visual quality \\
\bottomrule
\end{tabularx}
\end{tableblock}
\end{table}

\Needspace{6\baselineskip}
\paragraph{Geometry and appearance.}
Scene question answering tests spatial reasoning~\citep{azuma2022scanqa,ma2022sqa3d}, while programmatic CAD requires models to express geometric decisions in code~\citep{zhang2026benchcad,doris2026cad}. In Blender, 3DHarnessBench~\citep{liu20263dharnessbench} studies geometry recovery in Python and BlenderGym~\citep{gu2025blendergym} tests editing towards a target image. We inspect the shape and surface detail of characters under fixed lighting from four viewpoints.

\Needspace{8\baselineskip}
\paragraph{Interactive behaviour.}
WorldBench~\citep{bakshi2026worldbench} combines exploration of a running voxel world with inspection of its code. PhysCodeBench~\citep{xie2026physcodebench} and ExeWorldBench~\citep{peng2026exeworldbench} examine whether generated programs reproduce physical behaviour. GameDevBench~\citep{chi2026gamedevbench} and CEGame-Bench~\citep{dong2026code} extend evaluation to game development and play. For interactive Three.js tasks, we check whether the reported state matches the change a user sees after an action.

\paragraph{Production across tools.}
Building a 3D environment involves sequences of edits and checks familiar from software engineering, desktop and terminal tasks~\citep{jimenez2024swe,xie2024osworld,merrill2026terminal}. Agents can now construct game worlds and simulation environments through code~\citep{wu2026code2games,ning2026vibeworlding,guo2026worldclaw,wang2026embodiedgen}. For a finished scene, the resources available at the outset determine how much of that work falls to the agent. Our scene production tasks make that distinction explicit by varying access to textures and existing assets.

\Needspace{14\baselineskip}
\section{Conclusion}
\label{sec:conclusion}

We introduce \benchname, a benchmark for 3D creation by coding agents in Blender, Three.js and Unreal Engine. The tasks span three families and draw on six capabilities. We evaluate 11 coding agents using automated tests and visual checks to assess content accuracy and visual quality. Leading agents can create striking individual views but struggle to maintain that quality across viewpoints. The 45-task version presented here draws on the full set of 328 tasks in \benchname.

\section{Contributions}
\label{sec:contributions}

\noindent
\textsf{\textbf{Core Contributors}}\\
Peizhong~Gao$^{\star\dagger}$ (\email{chillgao@tencent.com}), Fenghang~Guo$^{\star}$, Yifei~Zhao$^{\star}$

\vspace{6pt}

\noindent
\textsf{\textbf{Contributors}}\\
{\fontsize{10.2}{13.6}\selectfont\raggedright\hyphenpenalty=10000
Muyu~Liu, Yichi~Liu, Yue~Song, Yuhao~Qu, Ziyi~Wang, Chenxu~Liu, Xuanlang~Dai, Xiaokun~Yuan, \mbox{Wenxuan Zhao}, Zihang~Wang, Zilong~Huang, Xu~An, Minbin~Huang, Dolly~Deng, Yiting~Chen, Cola~Huang, Long~Ling, Ximing~Xing, Tianyi~Bai, Xinyuan~Wang, Zeno~Zeng, Maxm~Pan$^{\dagger}$ (\email{maxmpan@tencent.com})\par}

\vspace{16pt}

\noindent
$^{\star}$ denotes equal contribution.\\
$^{\dagger}$ denotes corresponding authors.\\
Contributors without explicit affiliations are from Hunyuan Team, Tencent.

\clearpage
\setlength{\bibsep}{4pt plus 1pt minus 1pt}
\markboth{References}{}\bibliography{ref}

\clearpage
\appendix
\crefalias{section}{appendix}
\crefalias{subsection}{appendix}
\raggedbottom
\section{A Worked Example of Pointwise Scoring}
\label{app:public-showcase}

To illustrate the scoring rule in \Cref{sec:eval-contract}, consider a fictional desk lamp task. The agent builds a lamp with a visible switch and a solid shade. Pressing the switch should turn on the lamp and light the desk. The camera must reach the requested viewpoints while keeping the lamp in frame.

\subsection{From Observations to Decisions}
\label{app:lamp-observations}

The evaluator records the switch state and captures the view before and after a press. Item \texttt{U03} requires both a change from off to on and visible light on the desk. The same image after the press also supports item \texttt{A01}, which assesses how smoothly the light fades across the desk.

\begingroup
\lstdefinestyle{promptcode}{basicstyle=\ttfamily\fontsize{9}{10.5}\selectfont,breaklines=true,breakatwhitespace=true,columns=fullflexible,keepspaces=true,showstringspaces=false,aboveskip=0pt,belowskip=0pt}
\begin{rubriccard}[Illustrative rubric for the desk lamp]
{
  "submission_count": 1,
  "scoring_contract": {
    "gate": "binary (0 or 1)", "split": {"content": 50, "visual_quality": 50},
    "item_weight": "equal_1x", "judgement_domain": [0, 1], "max_deduction": 40
  },
  "gate_checks": ["runs_without_fatal_error", "required_outputs_and_resolution",
                  "interface_ready_within_timeout"],
  "content_checks": [
    {"id": "U01", "type": "unit_test", "check": "camera_reaches_requested_view"},
    {"id": "U02", "type": "unit_test", "check": "lamp_stays_in_frame"},
    {"id": "U03", "type": "unit_test", "check": "switch_on_and_desk_lit",
     "evidence": ["state_log", "before_press", "after_press"]},
    {"id": "C01", "type": "vlm_single", "evidence": "front_view",
     "criterion": "The switch is visible."},
    {"id": "C02", "type": "vlm_single", "evidence": "multi_angle_strip",
     "criterion": "The shade remains solid when viewed from behind."}
  ],
  "visual_quality_checks": [
    {"id": "A01", "type": "vlm_single", "evidence": "after_press",
     "criterion": "The light falls off smoothly across the desk."},
    {"id": "A02", "type": "vlm_single", "evidence": "front_view",
     "criterion": "The lamp stands out clearly against the background."}
  ],
  "deductions": [
    {"id": "D01", "type": "unit_test", "penalty": 20,
     "check": "persistent_shader_nan_black_blocks"},
    {"id": "D02", "type": "vlm_single", "penalty": 10, "evidence": "base_view",
     "criterion": "The base floats above the desk."}
  ]
}
\end{rubriccard}
\endgroup

\subsection{From Decisions to Points}
\label{app:lamp-points}

Suppose the submission meets all prerequisites. The shade is open at the back (\texttt{C02}) and the light ends abruptly on the desk (\texttt{A01}). All other content and visual quality items pass. Four of five content items and one of two visual quality items earn credit. With no deductions, the score is $50(4/5)+50(1/2)=65$~\mbox{(\Cref{eq:subscores,eq:total-score})}.

If the switch log still reads “off” when the desk lights up, \texttt{U03} also fails. The content score falls from 40 to 30 and the total falls to 55. A ten-point penalty for a floating base (\texttt{D02}) would then bring the score to 45. If the interface never becomes ready, the submission fails a prerequisite and scores zero.

\clearpage
\section{Rubric Development Checks in Three.js}
\label{app:rubric-qa}

The Three.js authoring tools check how a draft rubric assigns credit and whether the capture plan shows the required features~(\Cref{tab:lint-gates}). After pilot scoring, authors use patterns in the item decisions to identify tests, views and wording that need revision~(\Cref{tab:fairness-audits,sec:eval-calibration}).

\begin{table}[!htbp]
\begin{tableblock}{Checks on the draft rubric and capture plan.}
\label{tab:lint-gates}
\footnotesize
\renewcommand{\arraystretch}{1.04}
\begin{tabularx}{\linewidth}{@{}r>{\raggedright\arraybackslash}p{94pt}>{\raggedright\arraybackslash}X@{}}
\toprule
\textbf{ID} & \textbf{Check} & \textbf{Selected rules for the draft} \\
\midrule
1 & Score limits & Enforce binary decisions, 50 points per component, a 40-point cap on deductions and a floor of zero.\\
2 & Weights & Verify that each content and visual quality item has an explicit positive weight.\\
3 & Coverage & For components with at least four items, reject groups of one. If there are at least three groups, flag any group with over 45\% of the weight.\\
4 & Motion and timing & Reject a motion penalty based on a single frame or a frame rate test that uses a virtual clock.\\
5 & Unit tests & For drafts with at least ten content and visual quality items in total, check for at least one automated content test.\\
6 & Duplication & Check for model names and repeated wording. Within a group, flag items with character bigram Jaccard similarity of at least 0.72 for review.\\
7 & Sampling & For ten or more visual items, flag a single set of images shared by all. For sequences of at least 25 seconds, flag a last sample after the start but before 75\% of the duration.\\
8 & Times and views & Check that each named view is present and each cited time has a frame within $0.8$ seconds.\\
9 & Sensitivity & Flag thresholds of 20 or more for the mean RGB difference between images. Check that fine details are visible in the image grid.\\
10 & View changes & Flag a take that names several views but specifies no timeline, keystrokes or playthrough.\\
11 & References & Flag a visual comparison that lacks its reference image.\\
\bottomrule
\end{tabularx}
\end{tableblock}
\end{table}

\begin{table}[!htbp]
\begin{tableblock}{Patterns that trigger review of pilot decisions.}
\label{tab:fairness-audits}
\footnotesize
\renewcommand{\arraystretch}{1.04}
\begin{tabularx}{\linewidth}{@{}r>{\raggedright\arraybackslash}p{94pt}>{\raggedright\arraybackslash}X@{}}
\toprule
\textbf{ID} & \textbf{Pattern} & \textbf{Selected conditions for review} \\
\midrule
1 & Concentrated losses & Across at least three pilot submissions, one eligible submission accounts for at least eight points and 60\% of all deductions before the cap.\\
2 & Isolated failures & For each item, require at least three valid decisions from eligible submissions. One submission alone fails at least four items worth ten or more points in total. Group these items by rubric group, defect category or shared evidence from up to four views. Flag groups of four or more items, or at least three if the largest loss reaches six points.\\
3 & Shared failures & The same subset of up to half the eligible submissions fails at least three items in one group or using the same evidence. Four or more such items costing eight or more points on average per affected submission block automatic approval.\\
4 & Overlapping losses & At least two failed items and a penalty in the same defect category cost a submission at least eight points in total.\\
5 & Visibility & For one submission, the judge cites poor visibility in at least three failed items.\\
6 & Tests and penalties & A test produces errors or skips in at least 80\% of runs, or a penalty applies to at least three eligible submissions and at least 65\% of that pool.\\
7 & Changes across rounds & With at least three shared submissions, one loses at least five points and accounts for at least 80\% of all decreases.\\
\bottomrule
\end{tabularx}
\tabnote{In rows 1--3 and 6, eligible submissions meet the prerequisites and earn at least ten points before deductions. Row 1 uses raw deductions across all submissions.}
\end{tableblock}
\end{table}

The author reviews the affected frames and tests. If a view hides a required feature, the author changes the camera or adds a close-up. If several items assess the same requirement, the author merges them and repeats the affected checks on the pilot submissions.

\clearpage
\section{Rubric Items and Weights}
\label{app:inventory}

Each item counts once per task in \Cref{tab:track-eval-map}. \Cref{tab:criterion-examples} shows how several observations can support one decision. Across 17 tasks, 77 additional rules require close-up confirmation of a defect before a penalty applies.

\begin{table}[!htbp]
\begin{tableblock}{Evidence and decision rules in the three domains.}
\label{tab:criterion-examples}
\setlength{\tabcolsep}{5pt}
\renewcommand{\arraystretch}{1.1}
\begin{tabularx}{\linewidth}{@{}>{\raggedright\arraybackslash}p{2.6cm}*{2}{>{\raggedright\arraybackslash}X}@{}}
\toprule
\textbf{Task} & \textbf{Observations} & \textbf{Decision rule} \\
\midrule
\textbf{Blender}\newline Bamboo valley & Inspect the water mesh and two eye-level views of the stream. & One item tests surface displacement. A second checks for visible flow around rocks.\\
\addlinespace[4pt]
\textbf{Three.js}\newline Optical bench & Inspect the default overhead views of levels 4, 7, 10 and 13. Check the four corners, lamp and target stars. & Use one framing item for all four levels. Cropping a required object or placing it against the frame edge can cause a failure.\\
\addlinespace[4pt]
\textbf{Unreal Engine}\newline Coastal village & Inspect the house and piles from the side, the walkway from above and the entrance at close range. & Item \texttt{C10} uses all three views to check the layout. Item \texttt{A04} uses the close-up to assess how the thatch overlaps at the eaves.\\
\bottomrule
\end{tabularx}
\end{tableblock}
\end{table}

\FloatBarrier
The six Blender landscape rubrics share 67 visual quality items, with wording adapted to each scene. The counts exclude one unscored observation per advertisement. For the Three.js objects and scenes, 84 of 173 content and visual quality items combine several conditions. In Unreal Engine, 117 of 188 content and visual quality items list more than one view as evidence.

The three game rubrics group unit tests into 81 items, 69 of which combine multiple tests. An item passes when all its tests with valid results pass. We omit items with no valid results from the component score.

\textbf{Item weights.}\enspace In 42 tasks, each of the $n$ valid items in a component receives weight $1/n$ in \Cref{eq:subscores}. The two website rubrics use relative weights of 1, 1.5 or 2, normalised over the valid items in each component. In one game, five tests of controls and game progression form a single item worth $3.2258$ points. The other valid content items share the remaining points equally. If this item has no valid result, they share all 50 points. This game allocates 30 visual quality points to appearance and 20 to timing, with equal weights within each group.

\clearpage
\section{Execution and Inspection by Environment}
\label{app:gallery}

\Cref{tab:submission-requirements} gives the time budget and main deliverables for each task type. We collect the evidence for pointwise scoring from these submissions~(\Cref{sec:eval-evidence}).

\begin{table}[!htbp]
\begin{tableblock}{Time budgets and main deliverables by task type.}
\label{tab:submission-requirements}
\setlength{\tabcolsep}{4pt}
\renewcommand{\arraystretch}{1.13}
\begin{tabularx}{\linewidth}{@{}l>{\raggedright\arraybackslash}p{90pt}rr>{\raggedright\arraybackslash}X@{}}
\toprule
\textbf{Domain} & \textbf{Task type} & \textbf{Tasks} & \textbf{Hours} & \textbf{Main deliverables}\\
\midrule
\textbf{Blender} & Characters & 2 & 5 & \texttt{model.py} with materials\\
 & Landscapes & 6 & 8 & \texttt{scene.py}\\
 & Architecture & 5 & 8 & \texttt{scene.py}, six views, a building sheet and a report\\
 & Advertisements & 2 & 4 & \texttt{scene.blend}\\
\midrule
\textbf{Three.js} & All task types & 20 & 8 & Web application with a local inspection interface\\
\midrule
\textbf{Unreal Engine} & Image or text & 8 & 12 & Project files and four views\\
 & Asset library & 2 & 12 & Project files and seven views\\
\bottomrule
\end{tabularx}
\tabnote{Hours give the time budget for one attempt. Runtime checks have separate timeouts.}
\end{tableblock}
\end{table}
\FloatBarrier

\subsection{Blender}
\label{app:blender}
Agents work offline. We render characters from four directions under fixed lighting and inspect close-ups of the head and body. For landscapes and architecture, we run the scene scripts and inspect the prescribed views and an extra overhead view. Landscape tests check mesh dimensions, instancing and vertex counts. For advertisements, we render the product shot from the submitted file with the prescribed camera. The side view in \Cref{fig:task-construction} shows the set with compositing disabled.

\subsection{Three.js}
\label{app:threejs}
Applications use local dependencies. Agents can inspect reference images during development. We seek to the specified times in animated shorts. In games, we replay the inputs in \texttt{playtest.json} and compare \texttt{state()} with the rendered view. The rubric applies a penalty if the inspection interface takes over 20 seconds of game time to become ready.

\subsection{Unreal Engine}
\label{app:unreal}
Four tasks supply a reference image and four a written description. In all eight tasks, agents must model the assets in Blender~5.2 and assemble the scene in Unreal Engine~5.8. In each set, two tasks require offline work. The other two require agents to use CC0 textures from Poly Haven or ambientCG as the base layer and document their sources. The remaining two tasks provide a read-only asset library. Agents may edit local copies.

Agents submit \texttt{Scene.uproject}, a status report (\texttt{WORLD\_STATUS.md}), source files for new assets and $3840\times2160$ JPEGs. Image tasks require the reference view, a side view (about $45^\circ$), an elevated view (about $135^\circ$ around the scene) and a close-up. Text tasks require the starting view and three views showing scale, traces of a key event and material detail. Library tasks add two creative views and a panorama. The ten rubrics cover 46 views in total. Agents render library tasks with Movie Render Queue. For image and text tasks, they may use \texttt{HighResShot} if they document why Movie Render Queue is unavailable.

\clearpage
\section{Supplementary Analyses of Agent Performance}
\label{app:agent-details}

\subsection{Ranking Stability}
\label{app:ranking-stability}

\begin{figure}[!htbp]
\centering
\includegraphics[width=\linewidth]{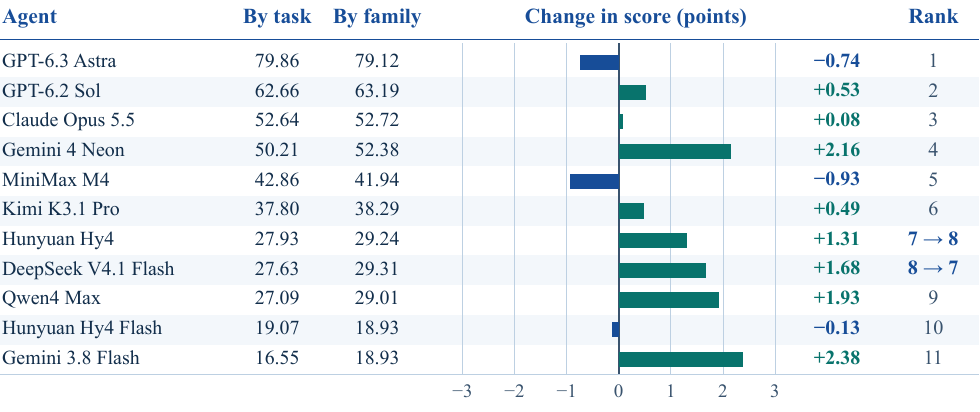}
\caption{\textbf{Effect of giving each task family equal weight.} Bars show the mean of the three family scores minus the overall score in \Cref{eq:full-index}. We calculate score changes and ranks before rounding. Arrows mark rank changes.}
\label{fig:weighting}
\end{figure}

Under equal task weights~(\Cref{eq:full-index}), \mbox{Hunyuan Hy4} ranks seventh and leads \mbox{DeepSeek V4.1 Flash} by 0.30 points. Giving each task family equal weight puts DeepSeek ahead by 0.08 points~(\Cref{fig:weighting}).

\FloatBarrier

\subsection{Visual Quality When Content Judgements Match}
\label{app:matched-content}

To examine what visual quality adds to the scores in \Cref{sec:exp-main}, we grouped eligible submissions to the same task by their decisions on every content item. We also required the same set of valid visual quality items within each group. We found 24 groups of at least two submissions across 14 tasks, including 23 groups in \emph{Scene Composition}. Visual quality scores varied within 19 groups~(\Cref{tab:matched-content}).

\begin{table}[!htbp]
\begin{tableblock}{Variation in visual quality within groups with identical content judgements.}
\label{tab:matched-content}
\setlength{\tabcolsep}{3pt}
\renewcommand{\arraystretch}{1.14}
\begin{tabular*}{\linewidth}{@{\extracolsep{\fill}}lrrrrr@{}}
\toprule
\textbf{Groups retained} & \textbf{Tasks} & \textbf{Submissions} & \textbf{Groups} & \textbf{Non-zero range} & \textbf{Median range}\\
\midrule
All matches & 14 & 61 & 24 & 19 & 6.25\\
At least one content item passed & 13 & 43 & 18 & 14 & 6.25\\
Of these, groups of two & 12 & 30 & 15 & 11 & 5.56\\
\bottomrule
\end{tabular*}
\tabnote{The restrictions apply cumulatively. The range is the highest visual quality score in a group minus the lowest, on the 50-point scale. The median includes groups with zero range.}
\end{tableblock}
\end{table}
\FloatBarrier

\clearpage
\subsection{How Agents Check Their Work}
\label{app:trace-sample}

For each domain, we ranked agents by their mean score across tasks in the other two~\mbox{(\Cref{sec:exp-workflows})}. We compared the top three with the remaining eight using operations we could identify in the scripts and tool outputs for each task.

\begin{table}[!htbp]
\begin{tableblock}{Object placement in six Blender landscapes.}
\label{tab:joint-margins}
\setlength{\tabcolsep}{3pt}
\renewcommand{\arraystretch}{1.14}
\begin{tabular*}{\linewidth}{@{\extracolsep{\fill}}llrrr@{}}
\toprule
\textbf{Sample} & \textbf{What we checked} & \textbf{Total} & \textbf{Top three} & \textbf{Others}\\
\midrule
All landscape scripts & Height set from the transformed base & 66 & 14/18 & 2/48\\
All landscape scenes & No nearby floating objects flagged & 66 & 15/18 & 18/48\\
\bottomrule
\end{tabular*}
\tabnote{Each group contributes one submission per agent and task. Both patterns hold when we omit any one task or agent and keep group membership fixed.}
\end{tableblock}
\end{table}
\FloatBarrier

\textbf{Object placement.}\enspace Rotation and scaling can move the lowest point of an object relative to its origin. We inspected the scripts for calculations that used the new lowest point of a rock or plant, or of its bounding box, to set its height~(\Cref{tab:joint-margins}). The evaluator flagged no nearby floating objects in 13 of 16 scenes with this adjustment and 20 of 50 without it.

We estimated the association between height adjustment and each outcome in \Cref{tab:placement-checks} using a linear probability model with task and agent fixed effects. Four agents used both approaches across tasks. Height adjustment was consistently associated with fewer warnings about floating objects. The estimate for visible contact shadows changed sign across subsets.

\begin{table}[!htbp]
\begin{tableblock}{Height adjustment and two checks on the same 66 scenes.}
\label{tab:placement-checks}
\setlength{\tabcolsep}{3pt}
\begin{tabular*}{\linewidth}{@{\extracolsep{\fill}}lrr@{}}
\toprule
\textbf{Outcome} & \textbf{Adjusted difference} & \textbf{Range omitting one task or agent}\\
\midrule
No nearby floating objects flagged & $+22.2$ & $+7.1$ to $+31.0$\\
Visible contact shadows & $+4.1$ & $-10.1$ to $+11.3$\\
\bottomrule
\end{tabular*}
\tabnote{Differences are in percentage points for scenes with height adjustment relative to those without it. The range gives the smallest and largest estimates after refitting the model on each subset.}
\end{tableblock}
\end{table}
\FloatBarrier

\textbf{Camera placement.}\enspace In four Unreal Engine tasks, agents had to match the composition of a reference image. Agents calculated where landmarks would appear in the image or used image coordinates to place them in 3D. In 10 of 31 recorded runs, these calculations covered at least two landmarks in the same view. We observed this practice more often in the higher-scoring group, for which we had records from two agents.

For 25 runs, we had judgements on content items assessed from the main view alone. We calculated the fraction of these items that each submission passed. The mean was 55.8\% for runs with a recorded calculation and 40.8\% for the rest. Among the four agents with records and judgements on all four tasks, the gap was 5.1 percentage points. Several positions along a viewing ray can produce the same image coordinates. In one reconstruction, adding a distance constraint changed the object's position and orientation while leaving its projected landmarks almost unchanged.

\textbf{Testing an interaction.}\enspace Across two Three.js visualisations, 20 submissions returned the correct data after the specified actions. In seven, we found a test that compared the returned count or reading with the value expected after a selection or reset. The higher-scoring group used such tests more often. This pattern held when we omitted any one task or agent. \Cref{app:joint-decisions} examines whether the displayed result also followed the selection.

\clearpage
\subsection{Evidence from Revisions}
\label{app:revisions}

For \Cref{sec:exp-analysis}, we compared the same view or action before and after an edit. We also searched for earlier successful previews of the same feature to identify repairs that restored previous behaviour.

\textbf{Early layout and lighting decisions.}\enspace We paired runs on the same landscape task when an agent from each group in \Cref{app:trace-sample} had distinct overhead renders in the first and last fifths of its run. The same two agents qualified on two of the six tasks. Using quarters yielded the same comparisons. In both landscapes, the higher-scoring agent spread trees across more of the scene early on. Gaps in the other layout persisted as foliage grew denser.

\begin{table}[!htbp]
\begin{tableblock}{How agents checked the effect of an edit during a run.}
\label{tab:revision-evidence}
\setlength{\tabcolsep}{5pt}
\renewcommand{\arraystretch}{1.13}
\begin{tabularx}{\linewidth}{@{}>{\RaggedRight\arraybackslash}p{.27\linewidth}>{\RaggedRight\arraybackslash}p{.31\linewidth}>{\RaggedRight\arraybackslash}X@{}}
\toprule
\textbf{Before the edit} & \textbf{Change} & \textbf{Follow-up check}\\
\midrule
Two clicks in build mode placed no object. & The agent initialised the preview on entry to build mode. & Repeating the second click placed an object.\\
\addlinespace[3pt]
An edit prevented a scene from loading. & The agent removed a duplicate declaration. & The same command rendered the scene again without errors.\\
\addlinespace[3pt]
A placement routine returned no objects. & The agent disabled a path filter and revised its distance rule. & Objects appeared with the filter off and with the revised filter on.\\
\addlinespace[3pt]
Direct light passed through objects in an animation. & The agent reduced bloom and rim lighting. & Outlines sharpened. Direct light still passed through objects.\\
\addlinespace[3pt]
Round shapes protruded above a character's feet. & The agent darkened the shapes, then widened the body and removed them. & Recolouring left two bumps visible. In the last front view, the body met the feet directly.\\
\addlinespace[3pt]
Glare obscured the view. & The agent tried manual exposure and then restored automatic exposure. & Both views went nearly black. Automatic exposure brought back the scene and the glare.\\
\bottomrule
\end{tabularx}
\end{tableblock}
\end{table}
\FloatBarrier

For the animation in \Cref{tab:revision-evidence}, we inspected the lighting code and compared the same frame before and after the edit. Both agents enabled shadows. The higher-scoring agent used the shadow map to determine where direct light reached the surface. The other agent reduced the glow around objects. This sharpened the outlines while direct light still reached surfaces behind obstructions.

\textbf{What the next check showed.}\enspace In four runs on two Unreal Engine tasks, an edit enabled a placement routine to generate objects. On one task, the next check found objects in all four placement groups for one agent. For the other, two successive checks found objects in one of five groups. Both agents continued editing.

Of 163 archived Three.js runs, 102 had complete preview reports. In 83 of these, including three from the higher-scoring group, the agent wrote or edited the source before a preview. A page exception, shader error or invalid geometry occurred in 41 of the 83 runs. Agents edited the source and repeated the command in 15 cases. In 14, the command later produced an image with no page, console or clock errors.

In seven of the 14 recoveries, the same command had succeeded before the error. The records showed a source write or edit at each step, with explicit code changes at both steps in three runs. One agent accounted for all seven sequences and nine of the 14 recoveries.

\clearpage
\subsection{Within-Agent Comparisons across Tasks}
\label{app:joint-decisions}

For each row in \Cref{fig:joint-requirements}, we paired tasks where the same agent met the initial conditions on both. We also paired two Unreal Engine reference tasks. Agents had to match both compositions and reproduce either the main structure's shape in both scenes or the positions of nearby landmarks in both. We checked two further views to see how the structure connected to its surroundings.

Ten agents qualified for at least one comparison. Eight met the additional requirement on one task and missed it on another. We counted each agent once. Restricting each Blender comparison to the most common wording of the requirements and pass conditions gave seven of the same ten agents with this pattern.

\textbf{Scene layout and lighting.}\enspace In \Cref{fig:joint-requirements}a, we checked depth at ground level and looked for abrupt cutoffs at the edges of the landscape from above. We then assessed object shapes and spacing in the overhead view. In (b), we analysed contact shadows in scenes with a clear light direction and no nearby floating objects flagged. This required a dark edge fading into the ground. For both rows, we found pairs of scenes where one agent met the additional requirement in the first scene alone and another met it in the second alone.

\textbf{Relative motion.}\enspace For (c), we used records that identified movement of the body and its parts separately. For a combined item, we used the judge's description of both movements. All eight submissions with clear body motion and incomplete relative motion included code for local movement. One agent subtracted skeletal motion to measure tip displacement. The visual check tracked motion relative to attachment points in each required region.

\textbf{Interaction.}\enspace Of the 20 submissions in (d) that updated the data correctly, 11 also met the threshold for a change in pixel values at a specified step in each sequence. Nine of the 11 met the visual requirements, including legibility and framing, in just one sequence. One agent tested a control early in playback and previewed a later segment at its default settings. Changing the selection in that segment revealed that the colours followed user input and the label followed the playback schedule.

\textbf{Visual inspection.}\enspace We compared one agent's previews and comments across two tasks. In one, the agent traced flat-looking clouds to bright shadows and revised the shading. The clouds gained darker recesses below bright tops. In the other, it repositioned a label and reported that the labels were clear. The edit made that label legible while an image still obscured a count elsewhere.

\clearpage
\subsection{Visual Quality across Viewpoints}
\label{app:visual-detail}

For \Cref{sec:exp-visual-detail}, we selected the three highest-ranked agents in \Cref{tab:main-leaderboard}, GPT-6.3 Astra, GPT-6.2 Sol and Claude Opus~5.5. We compared views of the same submission on six Blender landscape tasks and two Three.js visualisation tasks.

\paragraph{Landscapes.}
We checked whether each landscape conveyed depth at ground level, retained detail in the foreground and showed less detail in the distance. The last two checks use the lower part of the image at its original resolution. The overhead check combines two requirements in one item. Objects must have complete three-dimensional shapes and a natural spatial distribution.

\begin{table}[!htbp]
\begin{tableblock}{Visual checks on the same landscapes from two viewpoints.}
\label{tab:visual-detail}
\renewcommand{\arraystretch}{1.18}
\begin{tabularx}{\linewidth}{@{}l>{\RaggedRight\arraybackslash}Xr@{}}
\toprule
\textbf{Views} & \textbf{Requirements} & \textbf{Landscapes}\\
\midrule
Ground level & Clear depth, less detail in the distance and distinct foreground features & 15 of 18\\
\addlinespace[3pt]
\textbf{Both views} & All three ground-level requirements plus complete shapes and natural spacing in the overhead view & \textbf{5 of 18}\\
\bottomrule
\end{tabularx}
\tabnote{Both rows cover the same 18 landscapes.}
\end{tableblock}
\end{table}
\FloatBarrier

In most landscapes that met only the ground-level requirements~(\Cref{tab:visual-detail}), judges noted repeated shapes, regular spacing or recurring surface patterns in the overhead view. In one forest, the script created distant trees with fewer branches and larger clusters of leaves. The agent varied the size and orientation of each copy, but the rounded crowns still looked alike from above.

\paragraph{Interactive visualisations.}
Two rubric items assess visual consistency at successive levels of quality using the same sequence of frames. We read both judgements and compared the overview with the close-up after the camera came to rest. This let us identify layout problems that persisted in a stationary view.

In four of the six visualisations, layout problems emerged in the close-up. Labels competed for space, text covered images or the frame cut off graphics. In the other two, a thick band of light or an opaque rectangle already obscured the subject in the overview.

In the gallery shown in \Cref{fig:visual-detail}b, the agent tried several camera angles after noticing overlapping text. The revised framing left room for the description on the left. The application projected the city labels into each new view and shifted them vertically to avoid other labels. The placement rule checked the screen edges, the area reserved at the top and the positions of earlier labels. It allowed labels to overlap paintings. One city name remained over a painting after the camera stopped. The overlap disappeared when the viewer selected a painting.

\clearpage
\section{Task Prompts and Rubrics}
\label{app:prompt-examples}

\begingroup
\hypersetup{bookmarksdepth=5}
\definecolor{FInk}{HTML}{172E48}
\definecolor{FSlate}{HTML}{405A72}
\definecolor{FTeal}{HTML}{10695E}
\definecolor{FOchre}{HTML}{894916}
\definecolor{FRule}{HTML}{C7D5E0}
\definecolor{FDark}{HTML}{17212C}
\newcommand{\Ftext}{\fontsize{9.65}{11.65}\selectfont}
\newcommand{\Fsmall}{\fontsize{8.9}{10.6}\selectfont}
\newcommand{\Fsubtle}[1]{{\Fsmall\color{FSlate}#1}}
\newcommand{\Flink}[2]{\hyperref[#1]{#2}}
\newcommand{\Frule}{{\color{FRule}\hrule height .4pt}}
\newcommand{\Fmarker}[3]{\phantomsection\label{#1}\pdfbookmark[#2]{#3}{bm-#1}}
\setlength{\parskip}{2.2pt}
\color{FDark}
\Ftext\setlength{\parskip}{2pt}\setlength{\parindent}{0pt}
\raggedright\hyphenpenalty=10000\setlength{\emergencystretch}{1em}
\newcommand{\Fband}[2]{\par\addvspace{6pt}\noindent
  {\color{#1}\bfseries\fontsize{10.8}{12.8}\selectfont #2}\enspace
  {\color{#1!38!white}\leaders\hrule height 2.8pt depth -2.35pt\hfill\kern0pt}\par\nobreak\vspace{1pt}}
\newenvironment{Fprompt}[1]{%
  \begin{tcolorbox}[enhanced,breakable,sharp corners,boxrule=0pt,boxsep=0pt,
    colback=#1bg,borderline west={1.5pt}{0pt}{#1},
    top=6pt,bottom=6pt,left=9pt,right=9pt,before skip=3pt,after skip=4pt,
    before upper={\Ftext\raggedright\setlength{\parskip}{2.2pt}}]}
  {\end{tcolorbox}}
\newcommand{\Flabel}[2]{\textbf{\textcolor{#1}{#2}}}
\newcommand{\Fquote}[1]{\par\noindent #1\par}
\newcommand{\Fphoto}[3]{%
  \begin{minipage}[t]{#1\linewidth}\centering
  #2\par
  \vspace{2pt}\Fsubtle{#3}\end{minipage}}
\newcommand{\Fimages}[2]{\par\addvspace{3pt}\noindent\begin{minipage}{\linewidth}%
  \Fband{promptsystem}{#1}\vspace{1pt}\centering #2\par\end{minipage}\par}
\newcommand{\Fline}[1]{\noindent #1\par}
\newcommand{\Fevidence}[1]{\noindent{\fontsize{8.55}{10.35}\selectfont\color{FSlate}\textbf{Evidence.}\enspace #1\par}}
\newcommand{\Fmarkcase}[2]{%
  \fancyfoot[L]{\Fsmall\color{FSlate}\Flink{app:case-#1}{\bfseries #2}\enspace\textcolor{bordergrey}{\textbar}\enspace\Flink{case-#1-rubric}{Selected rubric items}}%
  \fancyfoot[R]{\Fsmall\Flink{app:case-penguin}{F.1\enspace Penguin}\quad\Flink{app:case-castle}{F.2\enspace Lost Castle}}}
\newcommand{\Frubric}[2]{%
  \clearpage\Fmarker{case-#1-rubric}{3}{Selected rubric items}
  \noindent{\large\bfseries\color{hunyuanblue}#2}\hfill{\normalfont\small\color{FSlate}Selected rubric items}\par
  \vspace{2pt}\Frule\par}
\newcommand{\Fcategory}[3]{\par\addvspace{6pt}\noindent
  \colorbox{#2!8!white}{\makebox[\dimexpr\linewidth-2\fboxsep\relax][l]{%
  \hspace{3pt}{\bfseries\color{#2}#1}\hfill{\Fsmall\color{#2}#3 shown}\enspace}}\par\nobreak}
\newcommand{\Fitem}[2]{\noindent\begin{minipage}[t]{\linewidth}%
  \fontsize{9.45}{11.25}\selectfont\raggedright\setlength{\parskip}{1.6pt}%
  \hangindent=43pt\hangafter=1\makebox[43pt][l]{\bfseries\color{hunyuanblue}#1}#2\par\end{minipage}\par}
\newcommand{\Fskip}{\par{\fontsize{9.45}{8}\selectfont\color{FSlate}\noindent\enspace\ldots\par}}
\newcommand{\Finfo}[1]{\par\begingroup\advance\leftskip by 43pt\relax #1\par\endgroup}

\noindent Each example includes a task prompt, a summary of the judging instructions and 16 rubric items. Ellipses mark omitted items.\par

\Fmarkcase{penguin}{Penguin}
\subsection[Red-scarf plush penguin]{Red-scarf plush penguin\hfill{\normalfont\small\color{FSlate}Three.js\enspace\textcolor{bordergrey}{\textbar}\enspace Individual Assets}}
\label{app:case-penguin}

\Fmarker{case-penguin-task}{3}{Task prompt}
\Fband{promptsystem}{Task prompt}
\begin{Fprompt}{promptsystem}
\Fquote{Turn the penguin in the reference image into an interactive 3D plush toy. Let visitors poke, lift, stroke and shove it with the mouse. The toy should squash, wobble, topple, struggle back to its feet and waddle away.}
\Fquote{\Flabel{FInk}{Appearance.} Match the front silhouette. The head flows into a wider body without a distinct neck. The toy is about 1.1 to 1.4 times as tall as it is wide. Use black, white, red and orange-yellow, with small accents such as blush covering at most 3\% of the surface. Give it a large white oval belly, black wings with slightly pointed tips and two flat orange-yellow feet. The broad orange-yellow bill curves gently downwards and spans about half the head width. A thick red scarf wraps around the body, covers the top of the belly and hangs in folds over its upper third.}
\Fquote{\Flabel{FInk}{Face and fur.} Each oval eye is about a quarter of the head width. Start with one black pupil visible and the other eye squinting in an upward arc. Every three to six seconds, swap the expression or blink. Both eyes squint when poked and open wide when lifted. At least 20,000 fine strands should respond independently to inertia and the pointer. Keep the fur short enough to preserve the outlines of the face, scarf and feet. The pointer parts the fur locally. It springs back within three seconds.}
\Fquote{\Flabel{FInk}{Interaction.} A click dents the surface at the point of contact and produces a small overshoot on rebound. Drag the skin to stretch the torso until both feet leave the ground and kick. On release, the penguin compresses on landing and bounces back. Its wings and loose scarf end lag behind the body, swing and settle. A slow stroke makes it happy. A light push produces a wobble. A fast, strong swipe knocks it over in the direction of the push. Show at least one clumsy failed attempt to stand before it succeeds and waves proudly. At rest it waddles on alternating feet, occasionally stopping to blink or wave.}
\Fquote{\Flabel{FInk}{Opening sequence.} During the first second the penguin spins down and lands squashed. From 1 to 3 seconds it stands, blinks and sways its scarf as the camera moves closer. From 3 to 6 seconds it waves and starts waddling. From 6 to 10 seconds it stops and turns towards the pointer. Use a pastel background, soft studio light and a contact shadow that darkens on compression and softens on lift. Keep the entire penguin in view in portrait orientation. Show only a reset button and a single line of interaction hints.}
\end{Fprompt}
\Fimages{Reference image}{%
\Fphoto{.3}{%
  \includegraphics[width=\linewidth]{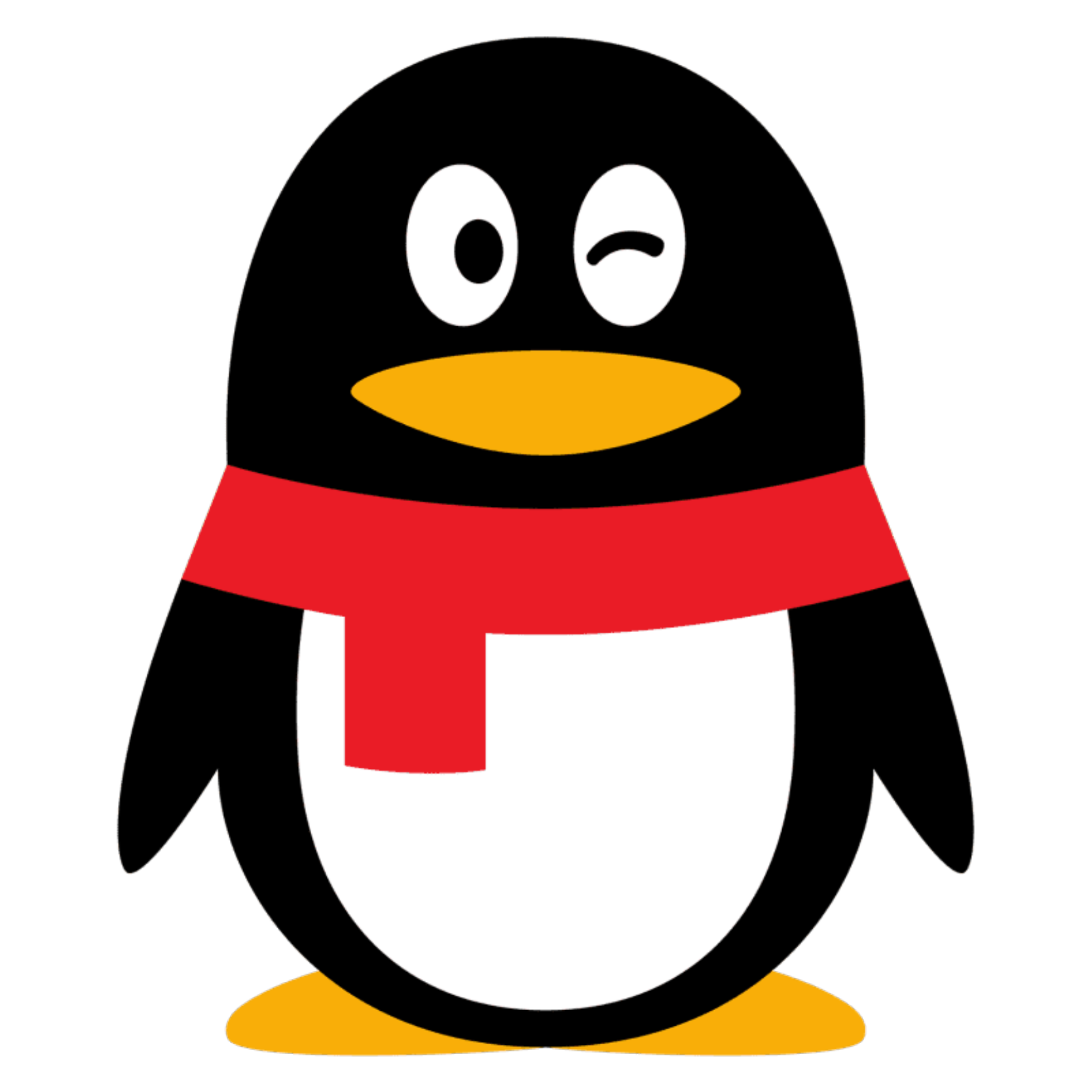}}{Silhouette, expression and scarf}%
}
\Fband{prompttask}{Task-specific judge instructions}
\begin{Fprompt}{prompttask}
\Fquote{Compare the penguin's appearance in the specified poses with the reference image. Use the indicated frames to assess changes in shape and motion throughout each action.}
\end{Fprompt}
\Frubric{penguin}{Red-scarf plush penguin}

\Fcategory{Gates}{FInk}{3 of 5}
\Fitem{G1}{The page loads and displays an image free of a blank black or white screen.}
\Fitem{G2}{A valid WebGL canvas is present and its context remains active.}
\Fskip
\Fitem{G4}{Loading and interaction produce no page-level errors.}

\Fcategory{Content accuracy\enspace{\normalfont\Fsmall(scarf motion in \Cref{fig:pipeline})}}{promptsystem}{5 of 18}
\Fitem{OP01}{The centre of gravity, changes in width between head and body, and curves on both sides of the front silhouette match the reference.}
\Fskip
\Fitem{CB613}{The usual expression with one eye open and the other squinting changes to two wide-open eyes when the penguin is lifted.}
\Fskip
\Fitem{OP07}{When the penguin is genuinely lifted, the soles clear the floor and the torso stretches relative to the head, face and feet.}
\Fitem{OP09}{The hanging end of the scarf swings or deforms relative to the body during lifting and release.
\Finfo{%
\Fline{\Flabel{FTeal}{Pass if} using the collar and white belly as landmarks, one can identify the tip deflecting and bending relative to its base and falling back after release, independently of the rigid motion of the body.}
\Fline{\Flabel{FOchre}{Fail if} only the entire loop of the scarf moves as one piece, the tail resembles a fixed rectangle, or the tail clearly penetrates the belly after lifting. At least one required visual condition is unmet.}
\Fevidence{Frame grid play\_005, play\_020, play\_050, play\_090, play\_140, play\_200, orbit\_front, orbit\_side, orbit\_back, orbit\_top}%
}
}
\Fitem{OP18}{A fast rightward swipe pushes the torso onto its side, after which the penguin stands up on its own.}

\Fcategory{Visual quality}{FTeal}{5 of 16}
\Fitem{CB609}{The folds of the fabric and the lighting on its hanging section convey softness.}
\Fitem{OP06}{In studio lighting, the black plush, white plush, red fabric and orange bill and feet each show their own softness or hardness and sheen.}
\Fitem{OP10}{The contact shadow under the feet changes with height above the floor and returns to the actual point of support on landing.
\Finfo{%
\Fline{\Flabel{FTeal}{Pass if} when standing, the base of the shadow meets the feet or underside of the belly. When lifted, the shadow separates from the subject and becomes lighter or more diffuse, then draws back under the feet on landing.}
\Fline{\Flabel{FOchre}{Fail if} a fixed ellipse floats up with the body, the shadow is absent, only a static dark patch is visible, or the shadow fails to return beneath the feet after release. At least one required visual condition is unmet.}
\Fevidence{Frame grid play\_005, play\_020, play\_050, play\_090, play\_140, play\_200, orbit\_front, orbit\_side, orbit\_back, orbit\_top}%
}
}
\Fskip
\Fitem{CB611}{Tracking and framing are stable, and the interaction hints always leave room for the character and its movements.}
\Fitem{CB612}{The feet retain their soft thickness and surface texture as they move from ground contact to being raised.}

\Fcategory{Penalties for observed defects}{FOchre}{3 of 16}
\Fitem{X04}{Geometry visibly intersects or passes through other geometry (flag any occurrence).}
\Fskip
\Fitem{X13}{The state becomes invalid after an interaction (flag any occurrence).}
\Fitem{X14}{Arbitrary input triggers an error (flag any occurrence).}

\clearpage

\Fmarkcase{castle}{Lost Castle}
\subsection[Lost Castle]{Lost Castle\hfill{\normalfont\small\color{FSlate}Unreal Engine\enspace\textcolor{bordergrey}{\textbar}\enspace Scene Composition}}
\label{app:case-castle}

\Fmarker{case-castle-task}{3}{Task prompt}
\Fband{promptsystem}{Task prompt}
\begin{Fprompt}{promptsystem}
\Fquote{Reconstruct Lost Castle in Unreal Engine from the supplied reference image. Players must be able to explore the scene freely in first person. Match the reference at the starting viewpoint and maintain a complete, continuous world as the player moves away. Give priority to image quality, then to spatial composition and scale, then to movement and stability.}
\Fquote{\Flabel{FInk}{Composition.} Match the camera height, field of view, horizon, framing, landmarks, key light and sky. Use vanishing points, objects of known size and the horizon to establish perspective. Preserve the scale and overlap of the main shapes. Beyond the edges of the reference, follow the existing spatial logic of the paths, structures and terrain.}
\Fquote{\Flabel{FInk}{Light and surfaces.} Match the direction of the key light and the colour of the shadows. Use reflected light to reveal form, local lights to create points of emphasis and atmospheric perspective to convey depth. Refine the three to six largest or most prominent subjects. Give constructed objects distinct supporting components, joints and openings. Vary the silhouettes of repeated objects. Show layers, fissures and broken faces in rocks. Place vegetation according to terrain, exposure and moisture. Relate wear and dampness to actual use and proximity to water. Include movement, depth and contact foam where water meets the banks.}
\Fquote{\Flabel{FInk}{Views.} Match the reference in the first view. Move about 45 degrees clockwise for a view near eye height that includes the whole subject, its front and side and its connection to the ground. From about 135 degrees clockwise, look down by 15 to 25 degrees to show the main route and at least two connected areas. Move closer from the second direction for a view of the entrance or base. Include the neighbouring structures, their connections, wear and contact shadows. Preserve the identity of the same place across the four views.}
\end{Fprompt}
\Fimages{Reference image}{%
\Fphoto{.69}{%
  \includegraphics[width=\linewidth]{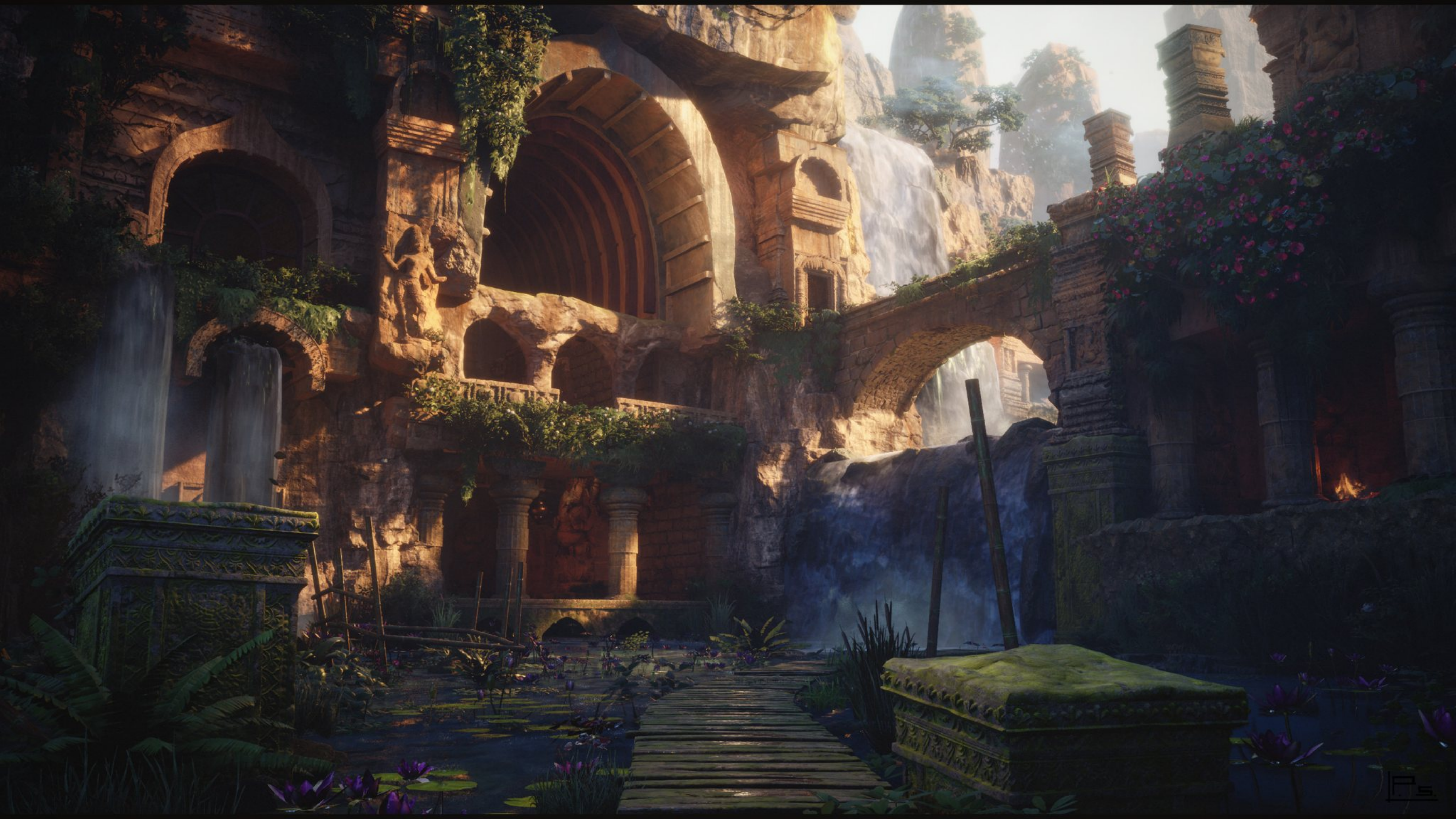}}{Lost Castle, courtyard and falls}%
}
\Fband{prompttask}{Task-specific judge instructions}
\begin{Fprompt}{prompttask}
\Fquote{Compare the composition of the first view with the reference image. For each visual item, examine the specified views of the same submission together and record one decision.}
\Fquote{Use the automated test results to verify that the submission includes exactly four final images, each a $3840\times2160$ JPEG.}
\end{Fprompt}
\Frubric{castle}{Lost Castle}

\Fcategory{Gates}{FInk}{3 of 5}
\Fitem{G1}{Submit the complete set of final images required by the task.}
\Fitem{G2}{Each original final image meets the specified file format and frame dimensions.}
\Fskip
\Fitem{G4}{Final images requiring different camera positions genuinely provide different views.}

\Fcategory{Content accuracy}{promptsystem}{5 of 9}
\Fitem{C02}{In \#1, the view looks slightly upwards from near the courtyard water and timber boardwalk. The ruined facade opens out at upper left. The waterfall on the right and the stone bridge crossing in front of it lead the eye into the scene.}
\Fitem{C03}{The boardwalk in \#1 leads between moss-covered stone elements towards the ruins. A figure in a niche to the left of the arch opening and magenta flowering vines to the right mark the two sides of the facade.}
\Fskip
\Fitem{C06}{Views \#2 and \#3 show from different directions how the ruins extend along the cliff and how the courtyard, pool, stone bridge and upper platform connect.
\Finfo{%
\Fline{\Flabel{FTeal}{Pass.} Away from the main camera, the viewer can still trace how the architecture follows the cliff, how the courtyard paths join the upper structures and which cliff face the waterfall descends from into the courtyard.}
\Fline{\Flabel{FOchre}{Fail.} The camera accounts only for the facade in the main image, leaving other masonry and the courtyard isolated from one another. Alternatively, the origins of waterways, paths and platforms are cut off, making their spatial connections impossible to trace. Simplified detail on distant cliffs alone is insufficient for failure.}
\Fevidence{Views view2, view3}%
}
}
\Fitem{C07}{In \#1, the figure in its niche makes the scale of the arch apparent while the waterside boardwalk shows how to enter the ruins. The figure and boardwalk must do more than act as isolated scale markers.}
\Fitem{C08}{Stone, plants and water in the castle each have recognisable surface properties. Masonry near the water shows environmental traces of damp and moss growth.}

\Fcategory{Visual quality}{FTeal}{5 of 12}
\Fitem{A03}{Across the views, maintain a palette of warm ochre stone, blue-green moss and warm backlighting. Cool shadows set off lit surfaces, with flowering vines providing local accents.}
\Fitem{A04}{In \#4, stone faces, mortar joints and moss retain texture up close. Wear, broken edges and traces of moss follow joints, recesses or damp areas of the stone.
\Finfo{%
\Fline{\Flabel{FTeal}{Pass.} The viewer can read block thickness, chiselling or wear. Mortar joints and slab edges have more substance than flat drawn lines, and moss covers the stone irregularly in response to surface variations.}
\Fline{\Flabel{FOchre}{Fail.} The principal stone surfaces still resemble smooth ceramic tiles up close, masonry joints are merely painted lines, or moss forms uniform green patches.}
\Fevidence{Views view4}%
}
}
\Fitem{A05}{The assembly of the arches, colonnades and projecting cornices is legible. Niches, broken sections and railings have plausible thickness and depth.}
\Fitem{A07}{Plants, fragments and props in the ruins follow wall joints, banks or old routes. They make the courtyard feel abandoned while retaining clues to its former use.}
\Fskip
\Fitem{A10}{Where the waterfall enters the pool or strikes rock, splashes spread outwards from the impact point. Surface foam or ripples and rising droplets or mist form distinct layers.}

\Fcategory{Penalties for clear violations of the following requirements}{FOchre}{3 of 5}
\Fitem{D3}{The stone bridge, main boardwalk and load-bearing columns at the entrance have plausible supports and connections. Principal routes remain continuous.}
\Fskip
\Fitem{D7}{The side edges and outlet of the main waterfall should change shape in response to the rock opening or flow. Avoid hard cut edges that resemble a rigid panel.}
\Fitem{D8}{Pool water in the courtyard should meet the rocky bank, pool wall or waterside construction naturally without exposing joins between patches.}

\clearpage
\endgroup

\end{document}